\documentclass[12pt,a4paper]{article}
\usepackage{anyfontsize}

\makeatletter
\renewcommand\normalsize{%
  \@setfontsize\normalsize{11.6pt}{13.8pt}%
  \abovedisplayskip 10pt plus 2pt minus 5pt%
  \belowdisplayskip \abovedisplayskip
  \abovedisplayshortskip 0pt plus 3pt%
  \belowdisplayshortskip 6pt plus 3pt minus 3pt%
}
\makeatother
\usepackage{amsmath, caption, longtable, paralist, amsfonts, amssymb, setspace}
\usepackage[top=1.5in, bottom=1.5in, left=1.1in, right=1.1in]{geometry}
\DeclareCaptionStyle{italic}[justification=centering]{labelfont={bf}, textfont={it}, labelsep=colon}
\usepackage{psfrag, epsf}
\usepackage[dvipsnames]{xcolor}
\usepackage{enumerate}
\usepackage{url} 
\usepackage{caption}
\usepackage{subcaption}
\usepackage{bbm, dsfont, mathpazo, bm}
\usepackage{comment}
\usepackage{amsthm}
\usepackage{float}
\usepackage{enumitem}
\usepackage{booktabs, microtype, rotating} 
\usepackage{xr-hyper}
\usepackage[pdftex,colorlinks=true]{hyperref}
\definecolor{darkblue}{rgb}{0,0,.6}
\hypersetup{citecolor=darkblue,linkcolor=darkblue,urlcolor=darkblue}

\newcommand{\blind}{0}

\newtheorem{proposition}{Proposition}

\usepackage{xcolor,colortbl}

\definecolor{Gray}{gray}{0.85}
\definecolor{LightCyan}{rgb}{0.88,1,1}

\newcolumntype{a}{>{\columncolor{Gray}}c}
\newcolumntype{b}{>{\columncolor{white}}c}

\usepackage{mathtools}
\usepackage{graphicx}
\usepackage{multirow}

\usepackage{algpascal}
\usepackage{amsmath, amssymb, amsthm}
\usepackage{textcomp}
\usepackage[export]{adjustbox}

\usepackage{tikz}

\usepackage{smartdiagram}
\usepackage[utf8]{inputenc}
\usetikzlibrary{arrows,positioning}
\usepackage{makecell} 
\setcellgapes{5pt}

\graphicspath{{plots/}}

\newsavebox\CBox

\usepackage{orcidlink}
\date{}
\AtBeginDocument{}
\usepackage{cleveref}
\usepackage{algorithm}
\usepackage{algpseudocode}
\usepackage{natbib}
\usepackage{notoccite}
\begin{document}
	
	\def\spacingset#1{\renewcommand{\baselinestretch}{#1}\small\normalsize} \spacingset{1}
	
	\if0\blind
	{
		\title{\bf A kernel-based approach to clustering nonlinear functional time series}
		\author{\'{A}ngel L\'{o}pez-Oriona\orcidlink{0000-0003-1456-7342}\thanks{Postal address: Department of Mathematics and Statistics, Zayed University, P.O. Box 19282, Dubai, United Arab Emirates. E-mail: lopezoriona@outlook.com}\\
        Department of Mathematics and Statistics\\
        Zayed University\\ Dubai, United Arab Emirates
        }
		\maketitle
	} \fi
		\if1\blind
	{
		\title{\bf A kernel-based approach to clustering functional time series}
	} \fi
	
	\bigskip
   \begin{abstract}

We propose a novel approach for clustering functional time series using the maximum mean discrepancy. The methodology is based on a dissimilarity measure that compares the joint distributions of lagged functional observations using a characteristic kernel defined on a suitable function space. An important advantage of the maximum mean discrepancy is its ability to detect arbitrary differences between probability distributions, making it particularly suitable for comparing functional time series with different marginal distributions and serial dependence structures. The proposed dissimilarity can capture differences in complex dynamics without assuming specific parametric models or relying on predefined dependence measures. By combining this dissimilarity with a $K$-medoids clustering algorithm, we aim to identify groups of functional time series sharing similar probabilistic properties. The performance of the proposed approach is compared with that of several competing methods through an extensive simulation study covering a broad range of functional time series models, including processes with nonlinear serial dependence, for which the proposed methodology exhibits particularly strong performance. Finally, the practical usefulness of the technique is illustrated through an application to financial functional time series.

		\vspace{.1in}
		
		
	\end{abstract}	
	
\doublespacing
	
\section{Introduction}\label{sectionintroduction}

Functional data arise in a wide range of scientific disciplines where the observations of interest are represented by curves or functions rather than individual numerical values. Common examples include daily temperature profiles in environmental science, intraday price curves in finance, and electricity consumption curves in energy studies. The inherently infinite-dimensional nature of functional data poses several statistical challenges, often requiring the development of specific methodologies that go beyond conventional techniques designed for finite-dimensional data \citep{ramsay1997functional, ferraty2006nonparametric, horvath2012inference}. When functional observations are collected sequentially over time, they give rise to the so-called functional time series (FTS). The analysis of such data requires statistical methods capable of accounting for both the functional nature of the observations and the potentially complex temporal dependence structures underlying their evolution \citep{bosq2000linear, hormann2012functional, amato2025functional}, together with specialized software tools for their practical implementation \citep{ftsa}.

Among the various statistical learning tasks involving time series data, clustering plays an important role as an exploratory tool. Its main objective is to organize a collection of unlabeled time series into groups such that objects belonging to the same group exhibit similar characteristics. From a statistical standpoint, a particularly interesting problem consists in grouping time series according to the stochastic mechanisms that govern their evolution. Such an approach facilitates the discovery of common temporal dynamics within potentially large collections of time series without necessarily imposing parametric assumptions on the underlying processes. The growing availability of time series datasets across numerous scientific disciplines has stimulated the development of a wide range of clustering methodologies \citep{liao2005clustering,aghabozorgi2015time,maharaj2019time}.

The problem of time series clustering has been extensively investigated in the context of series taking values in Euclidean spaces. Existing methodologies can be broadly classified into shape-based \citep{izakian2015fuzzy, wang2018time}, model-based \citep{frohwirth2008model, d2016garch}, and feature-based \citep{d2009autocorrelation, lopez2021quantile} approaches. Feature-based techniques are particularly suitable for clustering time series according to their underlying stochastic properties, since they represent each series through a set of statistical features intended to summarize relevant aspects of the data-generating process. The success of these techniques, however, is largely determined by the extent to which the chosen features reflect the differences between the underlying processes. For instance, relying exclusively on features that describe linear serial dependence may lead to poor clustering performance when the processes of interest differ primarily in their nonlinear temporal dynamics.

Despite the relevance of FTS in many applied domains, relatively few contributions have addressed the problem of clustering this type of data. \cite{vandelft2021similarity} developed a spectral clustering approach based on a dissimilarity measure comparing the second-order properties of nonstationary FTS through their time varying spectral density operators. Subsequently, \citet{tang2022clustering} proposed a clustering methodology based on functional panel data models that accounts for both temporal dynamics and patterns of variation within curves. More recently, \citet{lopez2025dependence} introduced fuzzy clustering procedures relying on a dissimilarity measure based on the functional quantile autocorrelation, which allows for the identification of complex nonlinear serial dependence structures. Despite these advances, the development of clustering approaches capable of comparing functional stochastic processes from a more comprehensive distributional perspective remains an important research direction.

A natural approach to comparing stochastic processes is to examine differences between their finite-dimensional distributions, as these distributions contain information about both the marginal behaviour and the temporal dependence structures of the processes. In the context of FTS, however, comparing the joint distributions of lagged observations is particularly challenging due to the infinite-dimensional nature of functional data. This motivates the use of statistical discrepancies that operate directly on probability distributions \citep{lamberti2013distances} and are well suited to functional spaces, without relying on specific distributional features or parametric assumptions about the underlying processes.

In this paper, we investigate the potential of the maximum mean discrepancy (MMD) \citep{gretton2012kernel} as a tool for clustering FTS. MMD is a kernel-based discrepancy that quantifies differences between probability distributions by representing them as elements of a reproducing kernel Hilbert space (RKHS). One of its most attractive properties is that, when a characteristic kernel is used, the discrepancy is zero if and only if the two distributions are identical. This property enables MMD to detect, in principle, any difference between probability distributions without restricting the comparison to a predefined set of statistical characteristics. In addition, the flexibility in the choice of the kernel makes MMD particularly suitable for dealing with probability distributions defined on infinite-dimensional functional spaces.

The primary goal of this work is to develop a novel MMD-based methodology for clustering FTS. The proposed approach relies on a dissimilarity measure that compares the joint distributions of lagged functional observations using suitable characteristic kernels defined on product functional spaces. This dissimilarity exhibits several desirable properties: (i) it directly accommodates the infinite-dimensional nature of functional observations, (ii) it can capture a wide range of differences in both marginal distributions and temporal dependence structures, having nice theoretical properties for clustering (see Proposition \ref{prop:consistency} in Section \ref{subsectiondissimilarity}), (iii) it requires no parametric assumptions about the underlying stochastic processes, and (iv) it enables the comparison of functional processes without resorting to a predefined set of dependence measures or statistical features.

The resulting dissimilarity is employed within a $K$-medoids clustering procedure designed to identify groups of FTS generated by similar stochastic processes. The effectiveness of the proposed methodology is evaluated through an extensive simulation study, in which its performance is compared with that of several competing approaches across a broad range of functional data-generating mechanisms. Special emphasis is placed on processes exhibiting complex nonlinear temporal dynamics, for which conventional clustering methods may struggle to identify the underlying group structure. The practical usefulness of the approach is further demonstrated through a real data application involving financial time series.

The rest of the paper is structured as follows. Section~\ref{sectionmmd} develops the proposed MMD-based dissimilarity measure for FTS, while Section~\ref{sectionclustering} presents the clustering methodology built upon this measure. Section~\ref{sectionss} evaluates the performance of the proposed approach against several competing methods through an extensive simulation study. Its practical utility is illustrated in Section~\ref{sectionapplications} through a real data application. Finally, Section~\ref{sectionconclusions} discusses the main findings and presents potential avenues for future research.

\section{Measuring dissimilarity between functional time series through maximum mean discrepancy}\label{sectionmmd}

In this section, we introduce a dissimilarity between FTS based on the comparison of their lagged joint distributions. To this end, we first review the main elements of the MMD framework, following \cite{gretton2012kernel}, and then adapt it to the FTS setting. Theoretical properties of the proposed dissimilarity are established and illustrated through a motivating example.

\subsection{Maximum mean discrepancy}\label{subsectionmmd}

Let $\mathcal{M}$ be a measurable space, and let $P$ and $Q$ be two probability measures defined on $\mathcal{M}$. Given a class of real-valued measurable functions $\mathcal{F}$ on $\mathcal{M}$ for which the corresponding expectations exist, the MMD between $P$ and $Q$ with respect to $\mathcal{F}$ is defined as \citep{gretton2012kernel}
\begin{equation}\label{eq:mmd_general}
\operatorname{MMD}_{\mathcal{F}}(P,Q)=\sup_{f\in\mathcal{F}}\left|\mathbb{E}_{X\sim P}[f(X)]-\mathbb{E}_{Y\sim Q}[f(Y)]\right|.
\end{equation}

The quantity in \eqref{eq:mmd_general} measures the discrepancy between two probability distributions by assessing the largest difference between the expectations of functions belonging to $\mathcal{F}$. Clearly, the ability of the MMD to distinguish between different probability distributions depends on the richness of the considered function class.

A particularly convenient formulation of the MMD is obtained by taking $\mathcal{F}$ to be the unit ball of an RKHS, denoted by $\mathcal{H}_k$, associated with a bounded, measurable, positive definite kernel $k:\mathcal{M}\times\mathcal{M}\to\mathbb{R}$. The kernel value $k(x,y)$ can be interpreted as a measure of similarity between the elements $x,y\in\mathcal{M}$. In this setting, a probability distribution $P$ can be represented as an element of $\mathcal{H}_k$ through its kernel mean embedding, given by
\begin{equation*}
\mu_P=\mathbb{E}_{X\sim P}[k(X,\cdot)],
\end{equation*}
whereas the kernel mean embedding of $Q$ is given by $\mu_Q=\mathbb{E}_{Y\sim Q}[k(Y,\cdot)]$.

By exploiting the so-called reproducing property of $\mathcal{H}_k$, namely $f(x)=\langle f,k(x,\cdot)\rangle_{\mathcal{H}_k}$ for every $f\in\mathcal{H}_k$ and $x\in\mathcal{M}$, the MMD associated with the unit ball of $\mathcal{H}_k$ can be expressed as
\begin{equation}\label{eq:mmd_rkhs}
\operatorname{MMD}_k(P,Q)=\|\mu_P-\mu_Q\|_{\mathcal{H}_k},
\end{equation}
where $\langle\cdot,\cdot\rangle_{\mathcal{H}_k}$ and $\|\cdot\|_{\mathcal{H}_k}$ denote the inner product and its induced norm in $\mathcal{H}_k$, respectively. Thus, the comparison of two probability distributions is formulated as the computation of a distance between their corresponding representations in a Hilbert space.

An important advantage of this formulation is that the MMD can be computed without explicitly constructing the kernel mean embeddings. Specifically, by squaring both sides of \eqref{eq:mmd_rkhs}, expanding the resulting squared norm and making use of the reproducing property, we obtain
\begin{equation}\label{eq:mmd_expectations}
\begin{split}
\operatorname{MMD}_k^2(P,Q)= {} & \mathbb{E}[k(X,X')]+\mathbb{E}[k(Y,Y')]-2\mathbb{E}[k(X,Y)],
\end{split}
\end{equation}
where $X$ and $X'$ are independent random elements with distribution $P$, $Y$ and $Y'$ are independent random elements with distribution $Q$, and the four random elements are mutually independent. The first two terms in \eqref{eq:mmd_expectations} quantify the expected similarity between observations drawn from the same distribution, whereas the third term accounts for the expected similarity between observations drawn from different distributions.

The choice of the kernel $k$ plays a fundamental role in the ability of the MMD to discriminate between probability distributions. In particular, of special interest are the so-called characteristic kernels \citep{sriperumbudur2010hilbert}. A kernel $k$ is said to be characteristic if the mapping $P\mapsto\mu_P$ is injective on the space of probability measures on $\mathcal{M}$. Consequently, for a characteristic kernel, we have
\begin{equation*}
\operatorname{MMD}_k(P,Q)=0\quad\Longleftrightarrow\quad P=Q.
\end{equation*}
This property makes the MMD particularly appealing for clustering purposes, since it allows the comparison of probability distributions without restricting attention to particular distributional characteristics, such as moments, quantiles or specific measures of dependence.

In practice, the probability distributions $P$ and $Q$ are usually unknown, and the MMD must be estimated from available observations. Let $x_1,\ldots,x_n$ and $y_1,\ldots,y_m$ be two collections of observations associated with $P$ and $Q$, respectively. The corresponding empirical probability measures are given by
\[
\widehat{P}_n=\frac{1}{n}\sum_{i=1}^{n}\delta_{x_i},\qquad \widehat{Q}_m=\frac{1}{m}\sum_{j=1}^{m}\delta_{y_j},
\]
where $\delta_x$ denotes the Dirac measure at $x$. Replacing the population measures in \eqref{eq:mmd_rkhs} with their empirical counterparts yields
\begin{equation}\label{eq:mmd_empirical}
\begin{split}
\widehat{\operatorname{MMD}}_k^2={}&\frac{1}{n^2}\sum_{i=1}^{n}\sum_{j=1}^{n}k(x_i,x_j)+\frac{1}{m^2}\sum_{i=1}^{m}\sum_{j=1}^{m}k(y_i,y_j)-\frac{2}{nm}\sum_{i=1}^{n}\sum_{j=1}^{m}k(x_i,y_j).
\end{split}
\end{equation}

The estimator in \eqref{eq:mmd_empirical} is commonly referred to as the biased estimator of the squared MMD \citep{gretton2012kernel}. Although an alternative estimator can be obtained by excluding the diagonal terms in the first two double summations and adjusting the corresponding normalization factors, the resulting expression may take negative values in finite samples. In contrast, the estimator in \eqref{eq:mmd_empirical} is always nonnegative, as it corresponds to the squared distance between the empirical kernel mean embeddings. This property makes it particularly suitable for the clustering problem considered in this work.

\subsection{An MMD-based dissimilarity between functional time series}\label{subsectiondissimilarity}

Let $\mathcal{X}=\{\mathcal{X}_t,t\in\mathbb{Z}\}$ and $\mathcal{Y}=\{\mathcal{Y}_t,t\in\mathbb{Z}\}$ be two strictly stationary functional stochastic processes, whose random elements take values in the separable Hilbert space $\mathcal{H}=L^2([0,1])$. Our aim is to develop a dissimilarity measure that quantifies the differences between the underlying probabilistic structures of the two processes. To this end, we propose to compare the joint distributions of lagged functional observations using the MMD framework introduced in Section~\ref{subsectionmmd}.

For a given lag $l\geq 1$, consider the pairs of functional random elements
\begin{equation*}
\mathcal{X}_t^{(l)}=(\mathcal{X}_t,\mathcal{X}_{t-l}),\qquad 
\mathcal{Y}_t^{(l)}=(\mathcal{Y}_t,\mathcal{Y}_{t-l}),
\end{equation*}
and let $P_l$ and $Q_l$ denote their respective probability distributions on the product space $\mathcal{H}\times\mathcal{H}$. By comparing $P_l$ and $Q_l$, one can assess differences between the two functional processes arising from both their marginal distributions and their serial dependence structures at lag $l$.

An essential step in constructing an MMD-based dissimilarity for FTS is the selection of a suitable kernel. In particular, the considered kernel should provide a meaningful assessment of the similarity between functional observations while allowing for the identification of general distributional differences. A natural choice in this setting is the Gaussian kernel defined on $\mathcal{H}$. Given two functional observations $x,y\in\mathcal{H}$, we consider
\begin{equation}\label{eq:functional_kernel}
k_\sigma^{(1)}(x,y)
=\exp\left(-\frac{\|x-y\|_{\mathcal{H}}^2}{2\sigma^2}\right),
\end{equation}
where $\|x\|_{\mathcal{H}}=\left(\int_0^1 x^2(u)du\right)^{1/2}$ denotes the usual norm on $\mathcal{H}$ and $\sigma>0$ is a bandwidth parameter governing the sensitivity of the kernel to differences between functional observations. The kernel in \eqref{eq:functional_kernel} quantifies the similarity between two curves in terms of their squared $L^2$ distance, assigning larger values to curves that are closer to each other in the functional space.

Since the proposed methodology involves the comparison of joint distributions of pairs of functional observations, we extend the kernel in \eqref{eq:functional_kernel} to the product space $\mathcal{H}\times\mathcal{H}$. For two pairs of functional observations $\boldsymbol{x}=(x_1,x_2)$ and $\boldsymbol{y}=(y_1,y_2)$, we define the product kernel
\begin{equation}\label{eq:bivariate_functional_kernel}
\begin{split}
k_\sigma^{(2)}(\boldsymbol{x},\boldsymbol{y})
&=\prod_{j=1}^{2}k_\sigma^{(1)}(x_j,y_j)=\exp\left(-\frac{1}{2\sigma^2}
\sum_{j=1}^{2}\|x_j-y_j\|_{\mathcal{H}}^2\right).
\end{split}
\end{equation}

The kernel in \eqref{eq:bivariate_functional_kernel} admits a natural interpretation, since the similarity between two pairs of functional observations is determined by the distances between their corresponding functional components.

An important property of the kernel in \eqref{eq:bivariate_functional_kernel} is that it is characteristic on $\mathcal{H}\times\mathcal{H}$. Indeed, the Gaussian kernel is known to be characteristic on any real separable Hilbert space \citep{wynne2022kernel,ziegel2024characteristic}. Since the product space $\mathcal{H}\times\mathcal{H}$, equipped with the norm
\[
\|\boldsymbol{x}\|_{\mathcal{H}\times\mathcal{H}}^2
=\|x_1\|_{\mathcal{H}}^2+\|x_2\|_{\mathcal{H}}^2,
\]
is itself a real separable Hilbert space and the kernel in \eqref{eq:bivariate_functional_kernel} is precisely the Gaussian kernel on this space, its characteristic property follows directly from the aforementioned results. This ensures that the MMD associated with $k_\sigma^{(2)}$ can, in principle, identify arbitrary differences between the probability distributions $P_l$ and $Q_l$.

Based on these considerations, we define a lag-specific discrepancy between the functional processes $\mathcal{X}$ and $\mathcal{Y}$ as
\begin{equation}\label{eq:lag_mmd}
d_l(\mathcal{X},\mathcal{Y})
=\operatorname{MMD}_{k_\sigma^{(2)}}(P_l,Q_l).
\end{equation}

Small values of $d_l(\mathcal{X},\mathcal{Y})$ indicate that the two processes exhibit similar joint distributions at lag $l$, whereas larger values reflect greater discrepancies between these distributions.

Restricting the comparison between functional processes to a single lag may overlook relevant aspects of their temporal dynamics. For this reason, we propose to combine the lag-specific discrepancies in \eqref{eq:lag_mmd} across a collection of lags. Let $\mathcal{L}=\{l_1,\ldots,l_L\}$ be a set of $L$ distinct positive integers. The proposed population dissimilarity between the two functional processes is defined as
\begin{equation}\label{eq:population_dissimilarity}
d_{\mathrm{MMD}}(\mathcal{X},\mathcal{Y})
=\left(\frac{1}{L}\sum_{l\in\mathcal{L}}
d_l^2(\mathcal{X},\mathcal{Y})\right)^{1/2}.
\end{equation}

By aggregating information from different lags, the dissimilarity in \eqref{eq:population_dissimilarity} provides a more comprehensive comparison of the probabilistic structures of the underlying functional processes. In particular, the characteristic property of the considered kernel guarantees that $d_{\mathrm{MMD}}(\mathcal{X},\mathcal{Y})=0$ if and only if $P_l=Q_l$ for every $l\in\mathcal{L}$. Thus, $d_{\mathrm{MMD}}$ defines a metric on the collection of joint distributions associated with the considered lags.

We next describe how the dissimilarity in \eqref{eq:population_dissimilarity} can be estimated in practice. Let $\boldsymbol{\mathcal{X}}=\{X_1,\ldots,X_{T_1}\}$ and $\boldsymbol{\mathcal{Y}}=\{Y_1,\ldots,Y_{T_2}\}$ denote two observed FTS of lengths $T_1$ and $T_2$, respectively, generated from the corresponding functional stochastic processes. For a given lag $l<\min(T_1,T_2)$, we consider the collections of pairs of lagged functional observations
\[
\boldsymbol{X}_t^{(l)}=(X_t,X_{t-l}),\qquad 
t=l+1,\ldots,T_1,
\]
and
\[
\boldsymbol{Y}_s^{(l)}=(Y_s,Y_{s-l}),\qquad 
s=l+1,\ldots,T_2.
\]

By applying the empirical formulation of the MMD in \eqref{eq:mmd_empirical} to these collections using the kernel in \eqref{eq:bivariate_functional_kernel}, we obtain the following estimator of the squared lag-specific discrepancy for the realizations $\boldsymbol{\mathcal{X}}$ and $\boldsymbol{\mathcal{Y}}$:
\begin{equation}\label{eq:empirical_lag_mmd}
\begin{split}
\widehat{d}_l^2(\boldsymbol{\mathcal{X}},\boldsymbol{\mathcal{Y}})
={}&\frac{1}{(T_1-l)^2}
\sum_{t=l+1}^{T_1}\sum_{s=l+1}^{T_1}
k_\sigma^{(2)}(\boldsymbol{X}_t^{(l)},\boldsymbol{X}_s^{(l)})+\frac{1}{(T_2-l)^2}
\sum_{t=l+1}^{T_2}\sum_{s=l+1}^{T_2}
k_\sigma^{(2)}(\boldsymbol{Y}_t^{(l)},\boldsymbol{Y}_s^{(l)})\\
&-\frac{2}{(T_1-l)(T_2-l)}
\sum_{t=l+1}^{T_1}\sum_{s=l+1}^{T_2}
k_\sigma^{(2)}(\boldsymbol{X}_t^{(l)},\boldsymbol{Y}_s^{(l)}).
\end{split}
\end{equation}

Finally, the proposed MMD-based dissimilarity between the observed FTS $\boldsymbol{\mathcal{X}}$ and $\boldsymbol{\mathcal{Y}}$ is given by
\begin{equation*}
\widehat{d}_{\mathrm{MMD}}(\boldsymbol{\mathcal{X}},\boldsymbol{\mathcal{Y}})
=\left(\frac{1}{L}\sum_{l\in\mathcal{L}}
\widehat{d}_l^2(\boldsymbol{\mathcal{X}}, \boldsymbol{\mathcal{Y}})\right)^{1/2}.
\end{equation*}

The proposed dissimilarity possesses several attractive properties for the problem of FTS clustering. First, the use of a characteristic kernel allows for the identification of arbitrary differences between the joint distributions of lagged functional observations, including those associated with complex nonlinear serial dependence structures. Second, the dissimilarity is formulated directly on the functional space, without requiring a preliminary dimension reduction step. Third, its computation involves neither the fitting of parametric models nor the selection of specific statistical features intended to summarize the underlying stochastic processes. Fourth, the proposed dissimilarity can naturally accommodate FTS of different lengths, which is a desirable property in several real-world applications.

The construction of the proposed dissimilarity involves two main choices, namely the set of lags $\mathcal{L}$ and the bandwidth parameter $\sigma$. While $\mathcal{L}$ determines the temporal scales at which the functional processes are compared, $\sigma$ controls the sensitivity of the kernel to differences between functional observations. Smaller values of $\sigma$ emphasize similarities between nearby curves in the functional space, whereas larger values lead to more gradual variations in kernel similarity as the distance between curves increases. Practical guidelines for the selection of these hyperparameters are provided in Section~\ref{sectionclustering}.

We next examine the asymptotic behaviour of the dissimilarity estimator. The following proposition establishes its strong consistency under mild conditions on the underlying functional stochastic processes.

\begin{proposition}\label{prop:consistency}
Let $\mathcal{X}=\{\mathcal{X}_t,t\in\mathbb{Z}\}$ and $\mathcal{Y}=\{\mathcal{Y}_t,t\in\mathbb{Z}\}$ be two strictly stationary and ergodic functional stochastic processes taking values in $\mathcal{H}$, and let $\boldsymbol{\mathcal{X}}=\{X_1,\ldots,X_{T_1}\}$ and $\boldsymbol{\mathcal{Y}}=\{Y_1,\ldots,Y_{T_2}\}$ denote their respective realizations of lengths $T_1$ and $T_2$. For a fixed, nonempty finite collection of positive lags $\mathcal{L}$ and a fixed bandwidth parameter $\sigma>0$, as $T_1,T_2\to\infty$,
\[
\widehat{d}_{\mathrm{MMD}}(\boldsymbol{\mathcal{X}},\boldsymbol{\mathcal{Y}})
\xrightarrow{\mathrm{a.s.}}
d_{\mathrm{MMD}}(\mathcal{X},\mathcal{Y}),
\]
where $\xrightarrow{\mathrm{a.s.}}$ denotes almost sure convergence. In particular, the estimated dissimilarity converges almost surely to zero if $P_l=Q_l$ for every $l\in\mathcal{L}$, and to a strictly positive constant otherwise.
\end{proposition}

\begin{proof}
For a given lag $l\in\mathcal{L}$, let $\widehat{P}_{l,T_1}$ and $\widehat{Q}_{l,T_2}$ denote the empirical probability measures associated with the collections of lagged functional observations, namely,
\[
\widehat{P}_{l,T_1}=\frac{1}{T_1-l}\sum_{t=l+1}^{T_1}\delta_{\boldsymbol{X}_t^{(l)}},
\qquad
\widehat{Q}_{l,T_2}=\frac{1}{T_2-l}\sum_{s=l+1}^{T_2}\delta_{\boldsymbol{Y}_s^{(l)}},
\]
where $\delta_{\boldsymbol{z}}$ denotes the Dirac probability measure at $\boldsymbol{z}$.

Since $\mathcal{X}$ and $\mathcal{Y}$ are strictly stationary and ergodic, the processes of lagged functional pairs $\{\mathcal{X}_t^{(l)},t\in\mathbb{Z}\}$ and $\{\mathcal{Y}_t^{(l)},t\in\mathbb{Z}\}$ are also strictly stationary and ergodic. Moreover, since $\mathcal{H}\times\mathcal{H}$ is a separable Hilbert space, it admits a countable convergence-determining class of bounded continuous functions. By applying the ergodic theorem to the functions in this class, we obtain
\[
\widehat{P}_{l,T_1}\xrightarrow{\mathrm{w}}P_l
\quad\text{and}\quad
\widehat{Q}_{l,T_2}\xrightarrow{\mathrm{w}}Q_l,
\qquad\text{almost surely},
\]
as $T_1,T_2\to\infty$, where $\xrightarrow{\mathrm{w}}$ denotes weak convergence of probability measures.

Consequently, by the preservation of weak convergence under the formation of product measures, we have
\[
\begin{aligned}
\widehat{P}_{l,T_1}\otimes\widehat{P}_{l,T_1}
&\xrightarrow{\mathrm{w}}P_l\otimes P_l,\\
\widehat{Q}_{l,T_2}\otimes\widehat{Q}_{l,T_2}
&\xrightarrow{\mathrm{w}}Q_l\otimes Q_l,\\
\widehat{P}_{l,T_1}\otimes\widehat{Q}_{l,T_2}
&\xrightarrow{\mathrm{w}}P_l\otimes Q_l,
\end{aligned}
\]
almost surely.

The estimator in \eqref{eq:empirical_lag_mmd} can be expressed as
\[
\begin{aligned}
\widehat{d}_l^2(\boldsymbol{\mathcal{X}},\boldsymbol{\mathcal{Y}})
={}&\iint k_\sigma^{(2)}(\boldsymbol{x},\boldsymbol{x}')
\,d\widehat{P}_{l,T_1}(\boldsymbol{x})\,d\widehat{P}_{l,T_1}(\boldsymbol{x}')+\iint k_\sigma^{(2)}(\boldsymbol{y},\boldsymbol{y}')
\,d\widehat{Q}_{l,T_2}(\boldsymbol{y})\,d\widehat{Q}_{l,T_2}(\boldsymbol{y}')\\
&-2\iint k_\sigma^{(2)}(\boldsymbol{x},\boldsymbol{y})
\,d\widehat{P}_{l,T_1}(\boldsymbol{x})\,d\widehat{Q}_{l,T_2}(\boldsymbol{y}).
\end{aligned}
\]
Since $k_\sigma^{(2)}$ is bounded and continuous, the preceding weak convergence results imply that
\[
\begin{aligned}
\widehat{d}_l^2(\boldsymbol{\mathcal{X}},\boldsymbol{\mathcal{Y}})
\xrightarrow{\mathrm{a.s.}}{}&
\iint k_\sigma^{(2)}(\boldsymbol{x},\boldsymbol{x}')
\,dP_l(\boldsymbol{x})\,dP_l(\boldsymbol{x}')+\iint k_\sigma^{(2)}(\boldsymbol{y},\boldsymbol{y}')
\,dQ_l(\boldsymbol{y})\,dQ_l(\boldsymbol{y}')\\
&-2\iint k_\sigma^{(2)}(\boldsymbol{x},\boldsymbol{y})
\,dP_l(\boldsymbol{x})\,dQ_l(\boldsymbol{y})=d_l^2(\mathcal{X},\mathcal{Y}).
\end{aligned}
\]

Since $\mathcal{L}$ is finite, the above convergence holds simultaneously for every $l\in\mathcal{L}$ almost surely. Hence, by continuity of the square root function,
\[
\begin{aligned}
\widehat{d}_{\mathrm{MMD}}(\boldsymbol{\mathcal{X}},\boldsymbol{\mathcal{Y}})
&=\left(\frac{1}{L}\sum_{l\in\mathcal{L}}\widehat{d}_l^2(\boldsymbol{\mathcal{X}},\boldsymbol{\mathcal{Y}})\right)^{1/2}\xrightarrow{\mathrm{a.s.}}
\left(\frac{1}{L}\sum_{l\in\mathcal{L}}d_l^2(\mathcal{X},\mathcal{Y})\right)^{1/2}=d_{\mathrm{MMD}}(\mathcal{X},\mathcal{Y}),
\end{aligned}
\]
which establishes the strong consistency of the proposed dissimilarity estimator.

Finally, since $k_\sigma^{(2)}$ is characteristic on $\mathcal{H}\times\mathcal{H}$, we have $d_l(\mathcal{X},\mathcal{Y})=0$ if and only if $P_l=Q_l$. Therefore, $d_{\mathrm{MMD}}(\mathcal{X},\mathcal{Y})=0$ if and only if $P_l=Q_l$ for every $l\in\mathcal{L}$, and is strictly positive otherwise. This completes the proof.
\end{proof}

Proposition \ref{prop:consistency} provides a theoretical justification for the use of the proposed dissimilarity in FTS clustering. As the series lengths increase, the dissimilarities between FTS generated from the same stochastic process tend to zero, whereas those between FTS generated from processes exhibiting different joint distributions at any of the considered lags tend to strictly positive values. This asymptotic separation between within-cluster and between-cluster dissimilarities constitutes a desirable property for clustering, particularly when differences between the underlying processes cannot be adequately characterized through conventional measures of serial dependence.

To illustrate the result established in Proposition \ref{prop:consistency}, we consider two functional autoregressive processes of order two, whose mathematical expressions are provided later in Scenario 1 of the simulation study (see Section \ref{subsectionsimulation}). Specifically, we consider the processes corresponding to the parameter configurations $(c_1,c_2)=(0.10,0.50)$ (Process 1) and $(c_1,c_2)=(-0.25,-0.30)$ (Process 2), with the aim of examining the behaviour of the estimated dissimilarity between independent realizations of the same process and between realizations of different processes as the series lengths increase. To this end, we consider common series lengths $T\in\{100,200,500,1000,2000,4000,8000\}$, with the functional observations being evaluated at $p=200$ equally spaced discretization points on the unit interval. The collection of lags for the computation of $\widehat{d}_{\mathrm{MMD}}$ is set to $\mathcal{L}=\{1,2\}$, thus respecting the order of the underlying stochastic processes. The bandwidth parameter $\sigma$ is kept fixed throughout the experiment. Its value is determined by applying the median heuristic (see Section \ref{subsectionimplementation}) to an independent preliminary collection comprising five realizations of length 200 from each of the two generating processes.

\begin{figure}[!htb]
\centering
\includegraphics[width=0.72\textwidth]{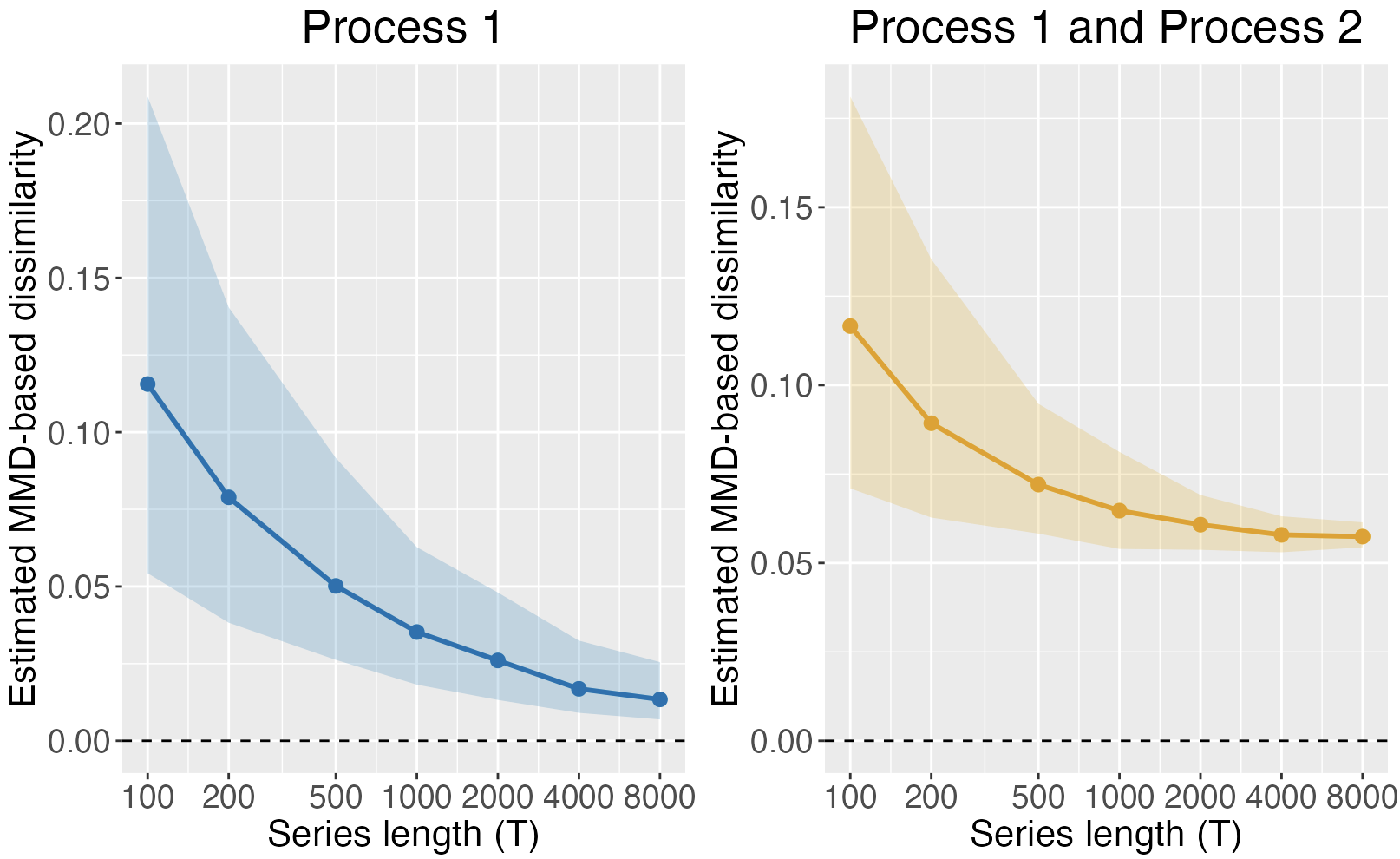}
\caption{Average estimated dissimilarity $\widehat{d}_{\mathrm{MMD}}$ between two realizations of Process 1 (left panel) and between realizations of Processes 1 and 2 (right panel), as a function of the common series length $T$. The shaded regions are delimited by the empirical 5th and 95th percentiles of the corresponding distributions.}\label{consistency}
\end{figure}

For each value of $T$, we independently generate two FTS of length $T$ from Process 1, denoted by $\boldsymbol{\mathcal{X}}^{(1)}$ and 
$\boldsymbol{\mathcal{X}}^{(2)}$, and one FTS of the same length from Process 2, denoted by $\boldsymbol{\mathcal{Y}}^{(1)}$. We then compute the dissimilarity $\widehat{d}_{\mathrm{MMD}}$ between $\boldsymbol{\mathcal{X}}^{(1)}$ and $\boldsymbol{\mathcal{X}}^{(2)}$ (same underlying process) and between $\boldsymbol{\mathcal{X}}^{(1)}$ and $\boldsymbol{\mathcal{Y}}^{(1)}$ (different underlying processes). This procedure is repeated over 200 Monte Carlo replications. Figure \ref{consistency} displays the average estimated dissimilarities as a function of the series length, with the left and right panels corresponding to the within-process and between-process dissimilarities, respectively. The shaded regions are delimited by the empirical 5th and 95th percentiles of the corresponding distributions. We observe that, as the series length increases, the estimated dissimilarity approaches zero when the FTS are generated from the same stochastic process, whereas it approaches a strictly positive value when the FTS are generated from different stochastic processes. This behaviour is in agreement with the results established in Proposition \ref{prop:consistency}.

\vspace{-0.8cm}

\section{Clustering functional time series}\label{sectionclustering}

Consider a collection of $n$ FTS, $\mathcal{S}=\{\boldsymbol{\mathcal{X}}^{(1)},\ldots,\boldsymbol{\mathcal{X}}^{(n)}\}$, where the $i$th series has length $T_i$, $i=1,\ldots,n$. Our goal is to partition the elements of $\mathcal{S}$ into $K$ clusters in such a way that series generated from similar functional stochastic processes are grouped together. To this end, we propose to combine the classical $K$-medoids clustering model with the dissimilarity $\widehat{d}_{\mathrm{MMD}}$ introduced in Section~\ref{subsectiondissimilarity}. Specifically, the objective is to determine a partition of $\mathcal{S}$ into $K$ clusters, $\boldsymbol{\mathcal{C}}=\{\mathcal{C}_1,\mathcal{C}_2, \ldots,\mathcal{C}_K\}$, and a set of $K$ representative series, $\widetilde{\mathcal{S}}=\{\widetilde{\boldsymbol{\mathcal{X}}}^{(1)},\widetilde{\boldsymbol{\mathcal{X}}}^{(2)},\ldots,\widetilde{\boldsymbol{\mathcal{X}}}^{(K)}\}\subseteq \mathcal{S}$, whose elements are referred to as medoids, solving the following minimization problem:
\begin{equation}\label{eq:kmedoids_objective}
\min_{\boldsymbol{\mathcal{C}},\widetilde{\mathcal{S}}}\sum_{k=1}^{K}\sum_{\boldsymbol{\mathcal{X}}^{(i)}\in\mathcal{C}_k}\widehat{d}_{\mathrm{MMD}}(\boldsymbol{\mathcal{X}}^{(i)},\widetilde{\boldsymbol{\mathcal{X}}}^{(k)}),
\end{equation}
subject to $\widetilde{\boldsymbol{\mathcal{X}}}^{(k)}\in\mathcal{C}_k$ for $k=1,\ldots,K$. Thus, the objective function in \eqref{eq:kmedoids_objective} quantifies the overall dissimilarity between the series in $\mathcal{S}$ and their corresponding cluster prototypes.

We resort to the Partitioning Around Medoids (PAM) algorithm \citep{kaufman2009finding} to obtain an approximate solution to the optimization problem in \eqref{eq:kmedoids_objective}. The algorithm takes as input the pairwise dissimilarity matrix associated with the collection $\mathcal{S}$ and the number of clusters $K$. A particularly attractive feature of this clustering approach is that each cluster is represented by an actual FTS from the original dataset, which provides a simple, natural way of interpreting the identified groups in practical applications.

As the dissimilarity $\widehat{d}_{\mathrm{MMD}}$ quantifies differences between the joint distributions of lagged functional observations, the resulting clustering procedure aims to group FTS according to similarities in both their marginal distributions and temporal dependence structures, without imposing parametric assumptions on the underlying stochastic processes.

The implementation of the proposed clustering methodology involves the selection of three hyperparameters: the number of clusters, $K$, the set of lags, $\mathcal{L}$, and the bandwidth parameter of the functional kernel, $\sigma$. If $K$ is not specified a priori, its value can be determined using internal cluster validity indices \citep{arbelaitz2013extensive}, such as the silhouette coefficient \citep{rousseeuw1987silhouettes}. The selection of $\mathcal{L}$ can be guided by a preliminary analysis of the temporal dependence structures of the FTS under consideration, potentially supplemented by formal tests for functional serial dependence, to identify the most relevant lags within the collection (see Section~\ref{sectionapplications}). As for the bandwidth parameter $\sigma$, a convenient data-driven choice is provided by the median heuristic \citep{garreau2017large}, a commonly adopted strategy in kernel-based statistical methods (see Section \ref{subsectionimplementation}).

\section{Simulation study}\label{sectionss}

An extensive simulation study was conducted to assess the performance of the proposed clustering methodology under different settings. An overview of the considered implementation is first given. The competing methods are then introduced, followed by a description of the simulation mechanism and a discussion of the obtained results. Additional experiments are then performed. An analysis of computation time is also provided. 

\subsection{Implementation}\label{subsectionimplementation}

The proposed clustering methodology is implemented in \texttt{R}. The squared $L^2$ distances involved in the computation of the kernel values are approximated using the trapezoidal rule. Unless otherwise stated, the bandwidth parameter $\sigma$ is selected according to the median heuristic \citep{garreau2017large}. Specifically, for a given collection of FTS and a set of lags $\mathcal{L}$, the pairs of functional observations associated with each lag $l\in\mathcal{L}$ are pooled across all FTS in the collection. The pairwise distances between the resulting elements are then computed with respect to the norm on $\mathcal{H}\times\mathcal{H}$. The bandwidth parameter $\sigma$ is subsequently set to the median of all distances obtained across the considered lags. The selected bandwidth is kept fixed for all pairwise comparisons between FTS and all lags in $\mathcal{L}$. The resulting MMD-based dissimilarity matrix is supplied to the function \texttt{pam()} available in the \texttt{R} package \textbf{cluster} \citep{cluster}. The functions implementing the proposed methodology are publicly available in the GitHub repository accompanying this paper.

\subsection{Competing methods}\label{subsectioncm}

The proposed clustering methodology is compared with analogous clustering approaches relying on alternative dissimilarities between FTS. All the competing dissimilarities are constructed from statistical estimators describing different aspects of the serial dependence structure of the underlying processes. The considered approaches are described below:

\begin{itemize}

    \item \textbf{An approach based on the functional autocorrelation kernel (FACK).} The conventional functional autocorrelation function (FACF), considered, e.g., by \citet{horvath2016adaptive} and \citet{kokoszka2017inference}, quantifies the magnitude of serial correlation at a given lag through the Hilbert--Schmidt norm of the corresponding autocovariance operator, normalized by the total variability of the functional process. However, summarizing the autocovariance kernel through a single scalar may result in a substantial loss of information, potentially limiting the discriminative ability of the FACF for clustering purposes. In particular, processes exhibiting different linear serial dependence structures, including associations of opposite signs, may give rise to identical FACF coefficients. To overcome this limitation in a clustering context, we consider the entire autocorrelation kernel, obtained by normalizing the autocovariance kernel by the total variability of the functional process. In this way, information about the magnitude, sign and structure of linear serial dependence across different regions of the functional domain is retained. In the numerical experiments conducted throughout the paper, given a set of lags $\mathcal{L}=\{l_1,\ldots,l_L\}$, each FTS is characterized by a collection of $L$ estimated autocorrelation kernels, one for each lag in $\mathcal{L}$. The FACK-based approach is implemented using some functions available in the \texttt{R} package \textbf{fdaACF} \citep{fdaacf}.

    \item \textbf{An approach based on the functional spherical autocorrelation function (FSACF).} Proposed by \citet{yeh2023functional}, the FSACF characterizes serial dependence by measuring the average cosine of the angle between lagged pairs of functional observations after centering them around their spatial median and projecting them onto the unit sphere. FSACF provides information not only about the strength of serial dependence but also about its direction, allowing for a distinction between positive and negative serial association. Furthermore, in contrast to autocovariance-based measures, the FSACF removes the magnitude of the centered functional observations, thereby reducing the influence of extreme curves and providing a more robust description of serial dependence. In the numerical experiments conducted throughout the paper, each FTS is represented by an $L$-dimensional feature vector comprising the estimated FSACF coefficients at the lags in $\mathcal{L}$. The FSACF-based approach is implemented using some functions available in the \texttt{R} package \textbf{FTSgof} \citep{ftsgof}.

    \item \textbf{An approach based on the functional quantile autocorrelation (FQA).} Introduced by \citet{lopez2025dependence}, the FQA extends the notion of quantile autocorrelation to the functional setting. Specifically, it measures the correlation between indicator variables associated with events in which the proportion of the functional domain over which an observation lies below a given quantile curve does not exceed a prescribed threshold. By considering different combinations of quantile levels and thresholds, the FQA provides information about temporal associations across different regions of the marginal distribution, thus allowing for the detection of complex nonlinear serial dependence structures that may not be captured by conventional autocorrelation measures. Following the notation of \citet{lopez2025dependence}, the FQA at a given lag depends on two probability levels $\tau,\tau'\in(0,1)$ and two thresholds $\beta,\beta'\in(0,1)$. In accordance with the recommendations in the original paper, we set $\tau=\beta$ and $\tau'=\beta'$, so that, for a fixed lag, the computation of the FQA is governed solely by the pair $(\tau,\tau')$. As in the original paper, we consider all pairs $(\tau,\tau')\in\{0.1,0.5,0.9\}^2$. Consequently, each FTS is characterized by a $9L$-dimensional feature vector containing the estimated FQA coefficients for all combinations of the considered probability levels and lags. The FQA-based approach is implemented using the functions provided by \citet{lopez2025dependence}. 

\end{itemize}

For the FACK-based approach, the dissimilarity between two FTS is defined as the $L^2$ distance between their corresponding collections of estimated autocorrelation kernels. For the approaches based on FSACF and FQA, the dissimilarities are given by the Euclidean distances between the corresponding feature vectors. To ensure a fair comparison, all competing dissimilarities are incorporated into the same $K$-medoids clustering framework as the proposed MMD-based dissimilarity. It is worth noting that, while the FQA-based clustering approach was already considered by \citet{lopez2025dependence}, the clustering methods based on FACK and FSACF are constructed specifically for the purposes of the present study. Their inclusion enables us to assess the performance of the proposed methodology against natural clustering alternatives relying on well-established measures of serial dependence for FTS.

We remark that the FTS clustering approaches proposed by \citet{vandelft2021similarity} and \citet{tang2022clustering} (see Section \ref{sectionintroduction}) are not included among the competing methods, as the former focuses on nonstationary FTS, whereas the latter considers clustering within a forecasting framework. Both approaches therefore address settings and objectives that differ from those considered in this paper.

\subsection{Simulation mechanism}\label{subsectionsimulation}

We consider three simulation scenarios, each involving four clusters, denoted by $\mathcal{C}_1$, $\mathcal{C}_2$, $\mathcal{C}_3$ and $\mathcal{C}_4$, associated with different functional data-generating processes. These four clusters define the true partition. The specific data-generating mechanisms are described below:

\begin{itemize}

    \item \textbf{Scenario 1.} We consider functional autoregressive processes of order two (FAR(2)) defined by
\[
\mathcal{X}_t(u)=\int_0^1\phi_{c_1}(u,v)\mathcal{X}_{t-1}(v)\,dv+\int_0^1\phi_{c_2}(u,v)\mathcal{X}_{t-2}(v)\,dv+\varepsilon_t(u), \qquad u\in[0,1],
\]
where $\{\varepsilon_t,t\in\mathbb{Z}\}$ is a sequence of i.i.d. standard Brownian motions and the autoregressive kernels are of the form $\phi_c(u,v)=c\exp\left(-\frac{u^2+v^2}{2}\right)$. The four clusters are generated by considering the parameter configurations
\[
(c_1,c_2)\in\{(0.10,0.50),(-0.25,-0.30),(-0.40,-0.20),(0.50,0.30)\}.
\]

    \item \textbf{Scenario 2.} We consider threshold functional autoregressive processes of order one (TFAR(1)) defined by
    \[
    \mathcal{X}_t(u)=
    \begin{cases}
        \displaystyle\int_0^1\phi_{c_1}(u,v)\mathcal{X}_{t-1}(v)\,dv+\varepsilon_t(u),
        & \text{if } r(\mathcal{X}_{t-1})\leq 0,\\[8pt]
        \displaystyle\int_0^1\phi_{c_2}(u,v)\mathcal{X}_{t-1}(v)\,dv+\varepsilon_t(u),
        & \text{if } r(\mathcal{X}_{t-1})>0,
    \end{cases}
    \]
    for $u\in[0,1]$, where the threshold functional $r$ is given by $r(f)=\int_0^1 f(v)\,dv$. The autoregressive kernels and the functional innovations are defined as in Scenario 1. The four clusters are generated by considering the parameter combinations
    \[
    (c_1,c_2)\in\{(-0.7,0.6),(-0.5,0.3),(0.3,-0.5),(0.6,-0.7)\}.
    \]

    \item \textbf{Scenario 3.} We consider functional generalized autoregressive conditional heteroskedastic processes of order $(1,1)$ (fGARCH(1,1)) defined by
    \[
    \mathcal{X}_t(u)=\sigma_t(u)\varepsilon_t(u),
    \]
    \[
    \sigma_t^2(u)=\delta(u)+\int_0^1\alpha_c(u,v)\mathcal{X}_{t-1}^2(v)\,dv
    +\int_0^1\beta_c(u,v)\sigma_{t-1}^2(v)\,dv,
    \]
    for $u\in[0,1]$, where $\delta(u)=0.01$ and the kernels $\alpha_c$ and $\beta_c$ are given by
    \[
    \alpha_c(u,v)=\beta_c(u,v)=cu(1-u)v(1-v).
    \]
    The innovations are generated according to
    \[
    \varepsilon_t(u)=\frac{\sqrt{\ln 2}}{2^{200u}}
    B_t\left(\frac{2^{400u}}{\ln 2}\right),
    \]
    where $\{B_t,t\in\mathbb{Z}\}$ is a sequence of i.i.d. standard Brownian motions. The four clusters are generated by considering the values $c\in\{3,7,11,14\}$. This scenario is motivated by the simulation experiments performed in \cite{aue2017functional}.

\end{itemize}

Taken together, the three scenarios provide a comprehensive framework for assessing the performance of the proposed clustering approach under substantially different forms of serial dependence. Specifically, Scenario 1 focuses on linear dependence structures involving multiple lags, whereas Scenario 2 introduces nonlinear dynamics through a regime-switching mechanism driven by the preceding functional observation. Finally, Scenario 3 considers processes exhibiting conditional heteroskedasticity, for which serial dependence is manifested through the evolution of the conditional variance rather than through linear autocorrelation. These settings allow us to evaluate the ability of the methodology to discriminate between functional stochastic processes exhibiting both conventional and more complex temporal dynamics.

The numerical experiments are conducted as follows. For each scenario, five independent FTS are simulated from each data-generating process (cluster), resulting in a collection of 20 series to be grouped. Two values of the common series length are considered, namely $T\in\{100,300\}$, and each functional observation is evaluated at $p=200$ equally spaced discretization points on $[0,1]$. A total of 200 Monte Carlo replications are performed for each combination of scenario and series length. In each replication, the proposed clustering methodology and the competing approaches are applied to the same collection of FTS. The number of clusters is fixed at $K=4$, corresponding to the number of distinct data-generating processes. The computation of the MMD-based dissimilarity and the statistical features underlying the competing approaches is carried out using the sets of lags $\mathcal{L}=\{1,2\}$ in Scenario 1 and $\mathcal{L}=\{1\}$ in Scenarios 2 and 3, in accordance with the orders of the corresponding data-generating models. Clustering accuracy is assessed by means of the adjusted Rand index (ARI), which measures the agreement between the obtained partition and the ground truth while accounting for agreement due to chance \citep{hubert1985comparing}. An ARI of 1 indicates perfect agreement, whereas values close to zero indicate agreement comparable to that expected by chance. Higher ARI values therefore correspond to better clustering performance.

\subsection{Results}\label{subsectionresults}

\begin{figure}[!htb]
\centering
\includegraphics[width=1\textwidth]{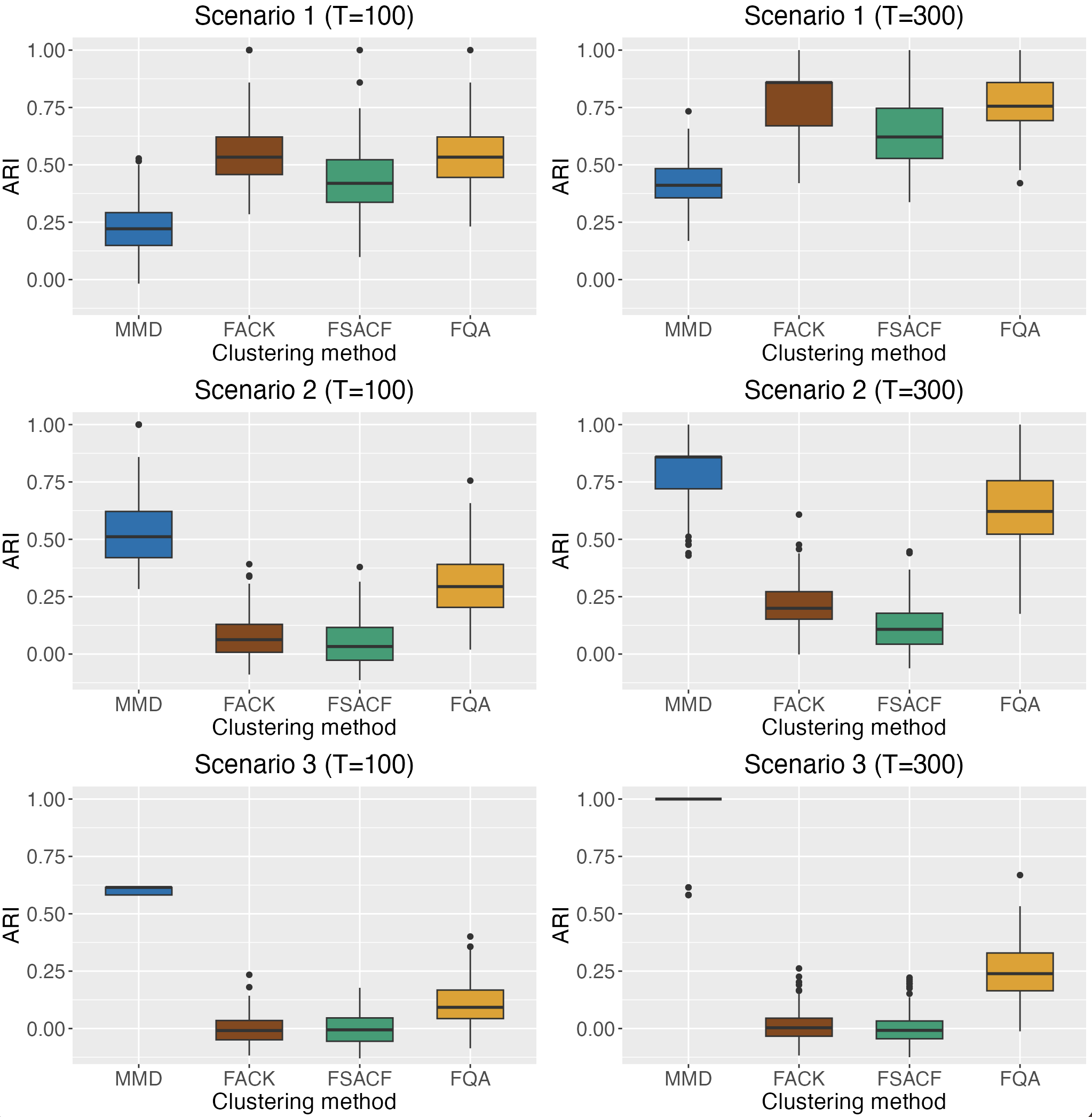}
\caption{Boxplots of clustering accuracy (ARI) for the four clustering methods in Scenarios 1, 2, and 3, for two values of the series length $T$.}\label{boxplots}
\end{figure}

Figure~\ref{boxplots} displays the boxplots of the ARI values obtained by the four clustering methods in Scenarios 1, 2 and 3 for the two considered series lengths. Several interesting findings emerge from the figure. First, increasing the series length generally improves the clustering accuracy of the considered approaches, although the extent of this improvement varies considerably depending on the scenario and the clustering method.

In Scenario 1, the methods based on FACK and FQA exhibit the best overall performance, followed by the FSACF-based approach, whereas the proposed MMD-based methodology attains the lowest ARI values for both series lengths. The good performance of the FACK-based approach is not surprising, since the differences between the underlying processes in this scenario are associated with their linear serial dependence structures, which are directly reflected in their autocorrelation kernels. Although the performance of the proposed methodology improves as the series length increases, these results suggest that, when differences between the underlying processes arise primarily from linear serial dependence, approaches relying on statistical features that effectively capture such differences may be more effective than a more general distributional approach.

The picture changes considerably in Scenario 2, where the proposed methodology clearly outperforms all competing approaches for both values of $T$. The FQA-based approach exhibits here the second-best performance, substantially outperforming the approaches based on FACK and FSACF. These results highlight the advantages of comparing the joint distributions of lagged functional observations through MMD, particularly in the context of nonlinear functional stochastic processes, where finding statistical features that effectively capture differences in serial dependence can be a challenging task.

The superiority of the proposed approach is particularly pronounced in Scenario 3. While the methods based on FACK and FSACF yield ARI values close to zero regardless of the series length, the MMD-based methodology achieves considerably higher clustering accuracy, attaining perfect clustering in most replications for $T=300$. The poor performance of the former approaches can be explained by the fact that serial dependence in fGARCH processes is manifested through the evolution of the conditional variance rather than through conventional serial correlation. In contrast, the FQA-based approach is able to capture differences in the nonlinear serial dependence structures of the underlying processes, as evidenced by its higher ARI values and the improvement in its performance as the series length increases. In fact, additional numerical experiments not reported here indicate that the ARI values attained by the FQA-based approach progressively approach one as the series length increases. Nevertheless, the proposed methodology achieves nearly perfect clustering with considerably shorter series, highlighting its superior finite-sample performance in this setting.

Overall, the results suggest that the proposed MMD-based clustering approach is particularly advantageous in the presence of complex nonlinear structures, for which methods relying on specific dependence features may fail to adequately capture the differences between the underlying functional processes.

\subsection{Additional experiments}\label{subsectionae}

The simulation scenarios considered above were primarily designed to assess the ability of the proposed clustering methodology to distinguish between functional stochastic processes exhibiting different serial dependence structures. However, by comparing the joint distributions of lagged functional observations through a characteristic kernel, the MMD-based dissimilarity can capture not only differences in serial dependence but also differences in marginal distributions. To illustrate this advantage over the considered competing dissimilarities based on specific measures of serial dependence, we develop an additional simulation scenario involving FTS that share a common autoregressive mechanism but exhibit different patterns of marginal functional variability.

In particular, let $\{\mathcal{Z}_t,t\in\mathbb{Z}\}$ be a functional stochastic process following the TFAR(1) model described in Scenario 2 with parameters $(c_1,c_2)=(-0.7,0.6)$. We construct the functional stochastic process $\{\mathcal{X}_t,t\in\mathbb{Z}\}$ as
\[
\mathcal{X}_t(u)=\mathcal{Z}_t(u)+a\xi_t\sin(2\pi u), \qquad u\in[0,1],
\]
where $\{\xi_t,t\in\mathbb{Z}\}$ is a sequence of i.i.d. standard Gaussian random variables independent of $\{\mathcal{Z}_t,t\in\mathbb{Z}\}$, and $a\geq 0$ controls the magnitude of the additional functional variability. The four clusters are generated by considering the values $a\in\{0,0.4,0.8,1.2\}$. We will refer to the above scenario as Scenario 4.

Note that, by construction, the processes in Scenario 4 share the same mean function and autocovariance kernels at all positive lags, but differ in their marginal covariance kernels, which are given by
\[
\operatorname{Cov}\big(\mathcal{X}_t(u),\mathcal{X}_t(v)\big)
=
\operatorname{Cov}\big(\mathcal{Z}_t(u),\mathcal{Z}_t(v)\big)
+a^2\sin(2\pi u)\sin(2\pi v).
\]

In particular, the pointwise marginal variance of $\mathcal{X}_t$ is given by
\[
\operatorname{Var}\big(\mathcal{X}_t(u)\big)
=
\operatorname{Var}\big(\mathcal{Z}_t(u)\big)
+a^2\sin^2(2\pi u), \qquad u\in[0,1],
\]
so that increasing $a$ leads to greater marginal variability in those regions of the functional domain where the sinusoidal component is nonzero.

\begin{figure}[!htb]
\centering
\includegraphics[width=0.80\textwidth]{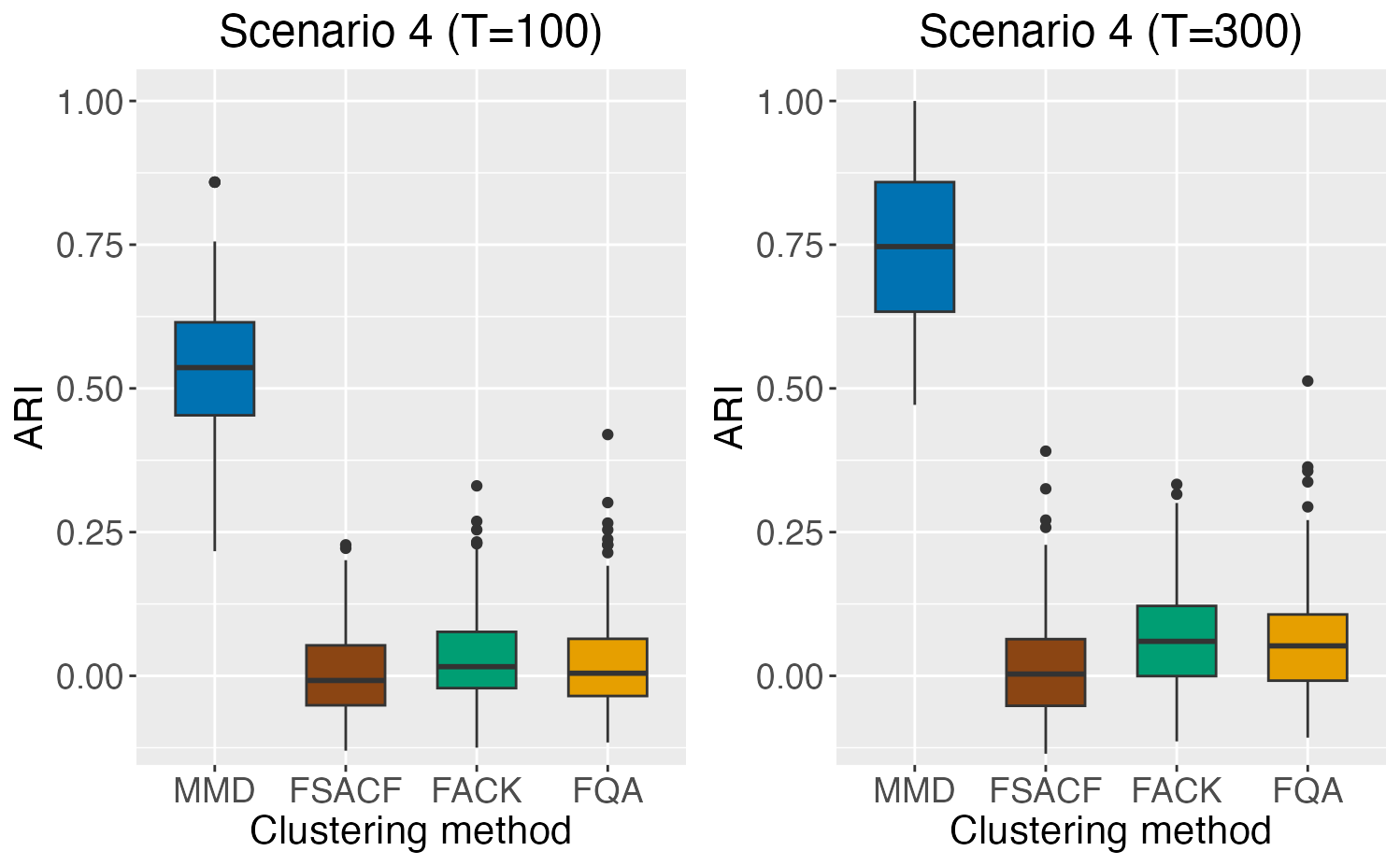}
\caption{Boxplots of clustering accuracy (ARI) for the four clustering methods in Scenario 4, for two values of the series length $T$.}\label{boxplots_marginal}
\end{figure}

In this additional scenario, we conduct a simulation experiment analogous to that described in Section~\ref{subsectionsimulation}, again fixing the number of clusters at $K=4$. For all clustering methods, the set of lags is $\mathcal{L}=\{1\}$, in accordance with the first-order structure of the underlying TFAR model. Figure~\ref{boxplots_marginal} displays the boxplots of the ARI values attained by the four clustering methods for $T=100$ and $T=300$. For both series lengths, the proposed methodology is the only approach that achieves substantial clustering accuracy. This result is not surprising, since the three competing approaches are designed to identify differences in the serial dependence structures of functional stochastic processes, whereas the differences between clusters in this scenario are primarily driven by their marginal behaviour. These findings further illustrate the broad applicability of the proposed methodology, which can accommodate differences in both marginal distributions and serial dependence structures within a unified clustering framework.

\subsection{Sensitivity to the bandwidth parameter}\label{subsectionbandwidth}

Throughout the preceding numerical experiments, the bandwidth parameter $\sigma$ of the Gaussian kernel was selected according to the median heuristic (see Section \ref{subsectionimplementation}). Although this heuristic provides a convenient data-driven criterion for bandwidth selection, different choices of $\sigma$ may affect the ability of the MMD-based dissimilarity to discriminate between the underlying stochastic processes and, consequently, the accuracy of the resulting clustering partition.

To assess the sensitivity of the proposed methodology to the choice of $\sigma$, we conduct an additional simulation experiment involving the four scenarios considered in the previous subsections, with $T=200$. Specifically, denoting by $\widehat{\sigma}_{\mathrm{Med}}$ the bandwidth obtained through the median heuristic, we consider the values
\[
\sigma=\kappa\widehat{\sigma}_{\mathrm{Med}},
\qquad \kappa\in\{0.25,0.5,1,2,4\}.
\]
For each scenario, 200 Monte Carlo replications are performed, keeping the remaining simulation elements unchanged. Within each replication, the proposed clustering procedure is applied to the same collection of FTS for each of the five bandwidth values. This allows us to assess the impact of selecting bandwidths smaller or larger than that prescribed by the median heuristic.

\begin{figure}[!htb]
\centering
\includegraphics[width=0.90\textwidth]{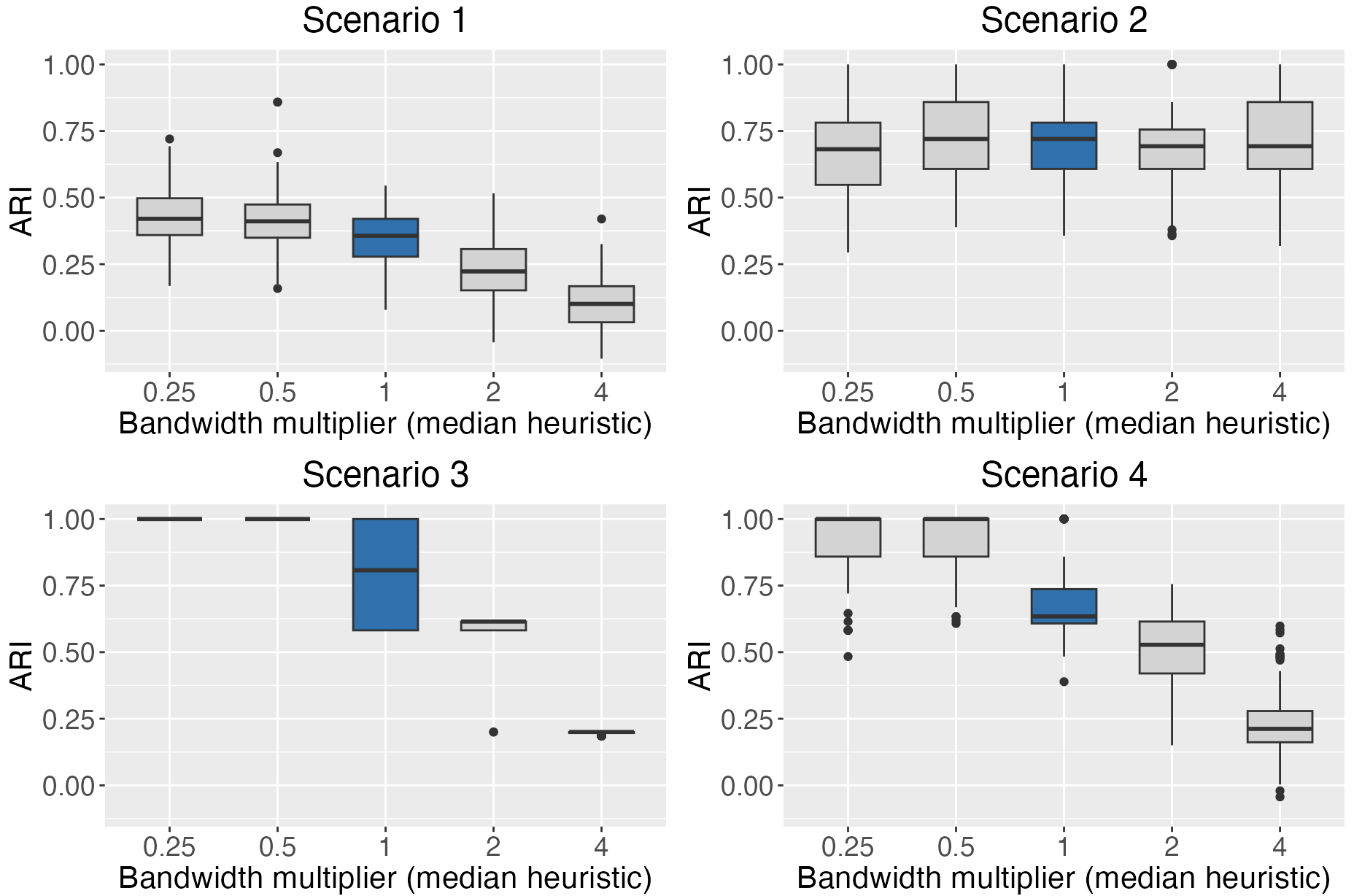}
\caption{Boxplots of clustering accuracy (ARI) for the proposed clustering method in Scenarios 1-4, for several choices of the bandwidth parameter $\sigma$. The series length is $T=200$.}\label{boxplots_bandwidth}
\end{figure}

Figure~\ref{boxplots_bandwidth} displays the distributions of the ARI values obtained for the five bandwidth choices in each of the four scenarios, with the results corresponding to the median heuristic highlighted in blue. We observe that the impact of the bandwidth parameter on clustering accuracy varies across scenarios.

In Scenario 1, bandwidths smaller than that prescribed by the median heuristic yield a moderate improvement in clustering accuracy, whereas increasing the bandwidth leads to a progressive deterioration in performance. In contrast, the results obtained in Scenario 2 are relatively stable across the considered bandwidth values, suggesting that the proposed methodology is less sensitive to the choice of this parameter in this particular setting. The effect of bandwidth selection is particularly pronounced in Scenarios 3 and 4. In Scenario 3, the ARI values are concentrated at one for $\kappa\in\{0.25,0.5\}$, indicating almost perfect recovery of the underlying clustering structure. Similarly, in Scenario 4, both bandwidth multipliers yield substantially higher clustering accuracy than the median heuristic. In both scenarios, increasing the bandwidth beyond the value prescribed by the median heuristic results in a considerable deterioration in clustering performance.

Overall, these results support the use of the median heuristic, adopted throughout the paper, as a reasonable default choice for the bandwidth parameter $\sigma$. Nevertheless, they also suggest that more tailored data-driven strategies for bandwidth selection could substantially improve clustering performance in certain settings. The development of a principled procedure for selecting $\sigma$ with the aim of maximizing clustering accuracy is beyond the scope of the present paper and is left for future research.

\subsection{Computational complexity and execution times}\label{subsectioncc}

We first examine the computational complexity of the proposed clustering methodology. For simplicity, consider a collection of $n$ FTS of common length $T$, observed over a grid of $p$ discretization points, and let $L=|\mathcal{L}|$ denote the number of considered lags.

For a given bandwidth parameter $\sigma$, the computation of the MMD-based dissimilarity between two FTS involves the construction of three Gaussian kernel matrices, which requires $O(T^2p)$ operations. Since these matrices are computed only once and subsequently used to obtain the lag-specific MMD discrepancies, the overall computational complexity of evaluating a single dissimilarity is $O(T^2(p+L))$. Consequently, constructing the complete pairwise dissimilarity matrix requires $O(n^2T^2(p+L))$ operations.

Once the dissimilarity matrix has been constructed, the PAM algorithm is applied. The computational complexity of this algorithm in the considered implementation (see Section \ref{subsectionimplementation}) is $O(Kn^2)$ for the initialization phase and $O(n(n-K)K)$ for each iteration of the SWAP phase. Denoting by $I$ the number of iterations of the latter phase, the overall computational complexity of the proposed methodology, for a given bandwidth, is
\[
O\left(n^2T^2(p+L)+Kn^2+In(n-K)K\right).
\]
The computational cost of constructing the dissimilarity matrix grows quadratically with both the number of FTS and the series length, and linearly with the number of discretization points and the number of considered lags. The computational cost associated with PAM further depends on the number of clusters (typically fixed in advance at a moderate value) and the number of iterations required for convergence. Note that, throughout the paper, the bandwidth parameter $\sigma$ is selected using the median heuristic. In the considered implementation, this step does not alter the overall order of computational complexity obtained above.

To complement the previous analysis and compare the computational efficiency of the proposed clustering methodology with that of the three competing approaches, we conduct an additional numerical experiment. Specifically, we consider the data-generating mechanisms in Scenario 1 and examine different combinations of the series length, $T\in\{100,200,400\}$, and the number of FTS, $n\in\{20,40,80\}$. The number of clusters is kept fixed at $K=4$, so that the considered collections comprise 5, 10 or 20 FTS per cluster. As in the previous experiments, we consider $p=200$ and $\mathcal{L}=\{1,2\}$.

For each combination of $T$ and $n$, 50 Monte Carlo replications are considered, with all four clustering methods applied to the same collection of FTS within each replication. Empirical computational efficiency is assessed in terms of the average execution time across the 50 replications. The recorded times include the computation of the corresponding dissimilarities or features and the execution of the PAM algorithm. All computations are performed in \texttt{R} (version 4.6.1) on a MacBook Pro equipped with an Apple M2 Pro processor (12 CPU cores) and 16 GB of RAM.

Table~\ref{tab:computation_times} reports the average execution times (in seconds) for the four clustering methods and the nine configurations considered. As expected from the preceding complexity analysis, the MMD-based approach is computationally more demanding than its competitors, with differences in execution times becoming more pronounced as both $n$ and $T$ increase. In particular, for the larger configurations, the execution time of the proposed methodology nearly quadruples when either the number of FTS or the series length is doubled, which is consistent with its theoretical computational complexity. Nevertheless, the execution times remain reasonable for the configurations considered, with the proposed approach requiring less than two minutes to cluster a collection of 80 FTS of length 400. These results highlight the trade-off between the computational efficiency of feature-based approaches and the greater flexibility offered by the proposed distributional approach.

\begin{table}[htbp]
\centering
\begin{tabular}{ccrrrr}
\toprule
& & \multicolumn{4}{c}{Clustering method} \\
\cmidrule(lr){3-6}
$n$ & $T$ & MMD & FACK & FSACF & FQA \\
\midrule
20 & 100 & 0.932 & 0.366 & 0.085 & 0.511 \\
   & 200 & 2.182 & 0.675 & 0.243 & 0.551 \\
   & 400 & 6.718 & 1.310 & 0.680 & 0.583 \\
\midrule
40 & 100 & 2.333  & 0.919 & 0.176 & 1.068 \\
   & 200 & 7.442  & 1.614 & 0.495 & 1.086 \\
   & 400 & 26.613 & 2.717 & 1.422 & 1.206 \\
\midrule
80 & 100 & 7.799   & 2.484 & 0.348 & 2.052 \\
   & 200 & 28.431  & 3.640 & 1.000 & 2.221 \\
   & 400 & 105.882 & 6.334 & 2.826 & 2.442 \\
\bottomrule
\end{tabular}
\caption{Average execution times (in seconds) across 50 Monte Carlo replications for the four clustering methods in Scenario 1, for different values of $n$ and $T$.}
\label{tab:computation_times}
\end{table}

\section{Application}\label{sectionapplications}

To illustrate the practical usefulness of the proposed clustering methodology, we consider a collection of FTS constructed from high-frequency financial data. The dataset, previously analysed by \citet{lopez2025dependence}, comprises intraday stock prices for 40 companies in the S\&P 500 index over the period from January 2, 2018, to December 31, 2020. The prices were obtained from Refinitiv DataScope (\href{https://select.datascope.refinitiv.com/DataScope/}{https://select.datascope}) at five-minute intervals during regular trading hours. The collection includes two groups of 20 securities associated with the communication services and energy sectors, respectively. The securities considered in each group, together with their corresponding stock symbols, are listed below:

\begin{itemize}
    \item \textbf{Communication services (CS):} Alphabet Class A (GOOGL), Alphabet Class C (GOOG), AT\&T (T), Charter Communications (CHTR), Cisco Systems (CSCO), Comcast (CMCSA), Electronic Arts (EA), Fox Corporation Class A (FOXA), Fox Corporation Class B (FOX), Interpublic Group (IPG), Live Nation Entertainment (LYV), Meta Platforms (META), Netflix (NFLX), News Corp Class A (NWSA), News Corp Class B (NWS), Omnicom Group (OMC), T-Mobile US (TMUS), Take-Two Interactive (TTWO), Verizon (VZ) and Walt Disney (DIS).

    \item \textbf{Energy (EN):} APA Corporation (APA), Baker Hughes (BKR), Chevron (CVX), ConocoPhillips (COP), Devon Energy (DVN), Diamondback Energy (FANG), EOG Resources (EOG), EQT Corporation (EQT), ExxonMobil (XOM), Halliburton (HAL), Hess Corporation (HES), Kinder Morgan (KMI), Marathon Oil (MRO), Marathon Petroleum (MPC), Occidental Petroleum (OXY), ONEOK (OKE), Phillips 66 (PSX), Pioneer Natural Resources (PXD), Schlumberger (SLB) and Valero Energy (VLO).
\end{itemize}

\begin{figure}[!htb]
\centering
\includegraphics[width=1\textwidth]{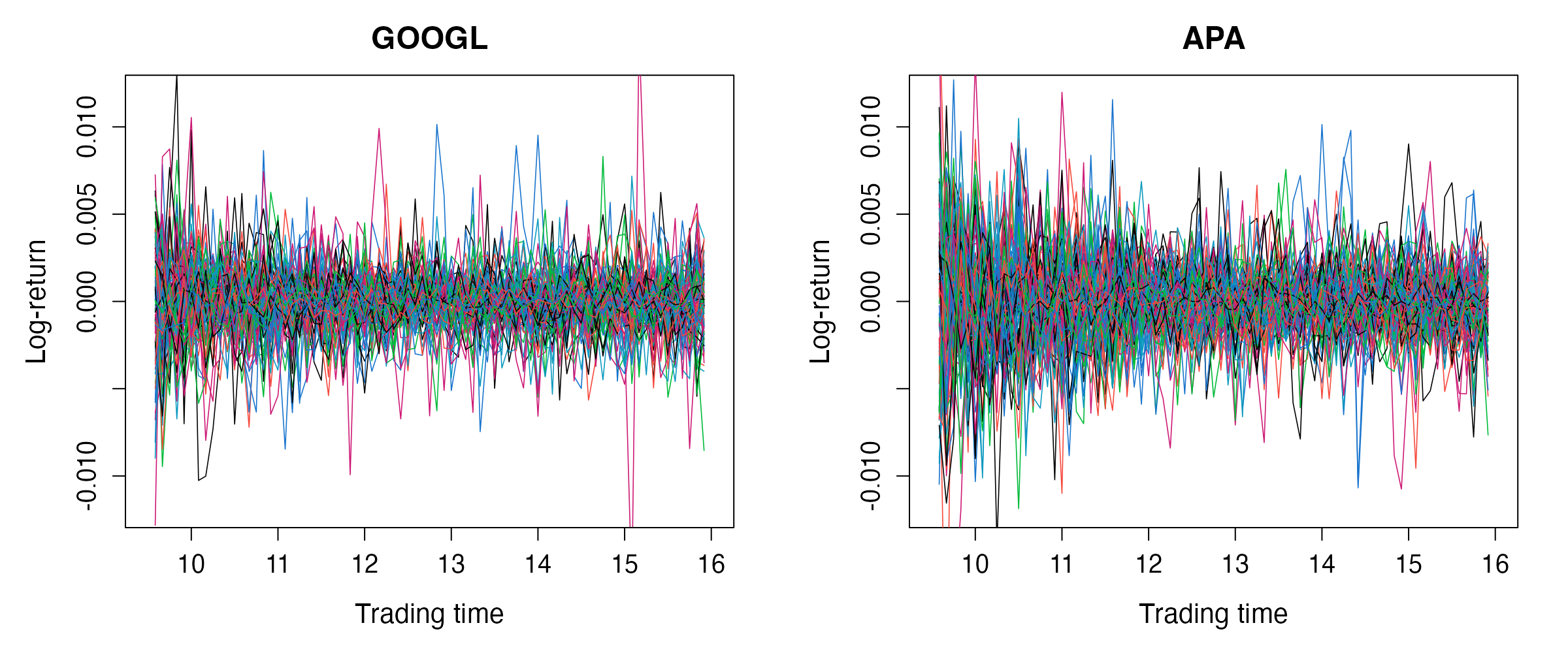}
\caption{\small First 100 curves of the functional time series of intraday log-returns for GOOGL (left panel) and APA (right panel).}
\label{financial_fts}
\end{figure}

For each security, we construct a FTS by treating the intraday price profile on each trading day as a functional observation. The resulting collection consists of 40 FTS of length $T=756$, with each curve evaluated at 78 discretization points, corresponding to the five-minute observation frequency over the daily trading session of 6.5 hours. To mitigate the nonstationary behaviour of stock prices, we transform these observations into intraday log-returns. Let $P_{i,t,j}$ denote the $j$th five-minute closing price of the $i$th security on trading day $t$. The corresponding intraday log-returns are computed as
\[
R_{i,t}(u_j)=\log P_{i,t,j+1}-\log P_{i,t,j},
\]
for $i=1,\ldots,40$, $t=1,\ldots,756$ and $j=1,\ldots,77$, where $u_j=(j-1)/76$. In this way, we obtain a collection of 40 FTS of intraday log-returns, each consisting of 756 functional observations evaluated at $p=77$ equally spaced points on $[0,1]$. For illustrative purposes, Figure \ref{financial_fts} displays the first 100 daily curves of intraday log-returns for GOOGL and APA.

Financial returns often exhibit complex nonlinear serial dependence structures, particularly in their volatility dynamics. From a financial perspective, the temporal dynamics of these series are likely to be influenced by the sector to which the corresponding securities belong. This relationship was investigated by \citet{lopez2021quantile} in the context of real-valued multivariate financial time series and was subsequently explored in the functional setting by \citet{lopez2025dependence} using the dataset considered here. In the present application, we revisit this problem using the proposed MMD-based dissimilarity. This choice is further motivated by the results obtained in Scenario 3 of the simulation study (see Section \ref{subsectionresults}), where the proposed methodology achieved substantially higher clustering accuracy than the competing approaches when discriminating between fGARCH(1,1) processes. Given the relevance of this class of functional processes for modelling financial returns, these findings provide additional motivation for applying the proposed methodology to the considered dataset.

For the computation of the proposed MMD-based dissimilarity, we consider the collection of lags $\mathcal{L}=\{1\}$, thus comparing the joint distributions of intraday log-return curves corresponding to consecutive trading days. This choice is based on the lag selection procedure employed by \citet{lopez2025dependence} in the analysis of the same dataset, which relies on distance correlation-based tests to identify significant serial dependence at different lags. Consequently, the dissimilarity between two FTS $\boldsymbol{\mathcal{X}}$ and $\boldsymbol{\mathcal{Y}}$ in this application reduces to $\widehat{d}_{\mathrm{MMD}}(\boldsymbol{\mathcal{X}},\boldsymbol{\mathcal{Y}})=\widehat{d}_1(\boldsymbol{\mathcal{X}},\boldsymbol{\mathcal{Y}})$. The bandwidth parameter $\sigma$ is selected according to the median heuristic described in Section \ref{subsectionimplementation}, using the entire collection of 40 FTS. Based on these choices, we construct a $40\times40$ dissimilarity matrix, which serves as the basis for the subsequent exploratory and clustering analyses.

\begin{figure}[!htb]
\centering
\includegraphics[width=0.85\textwidth]{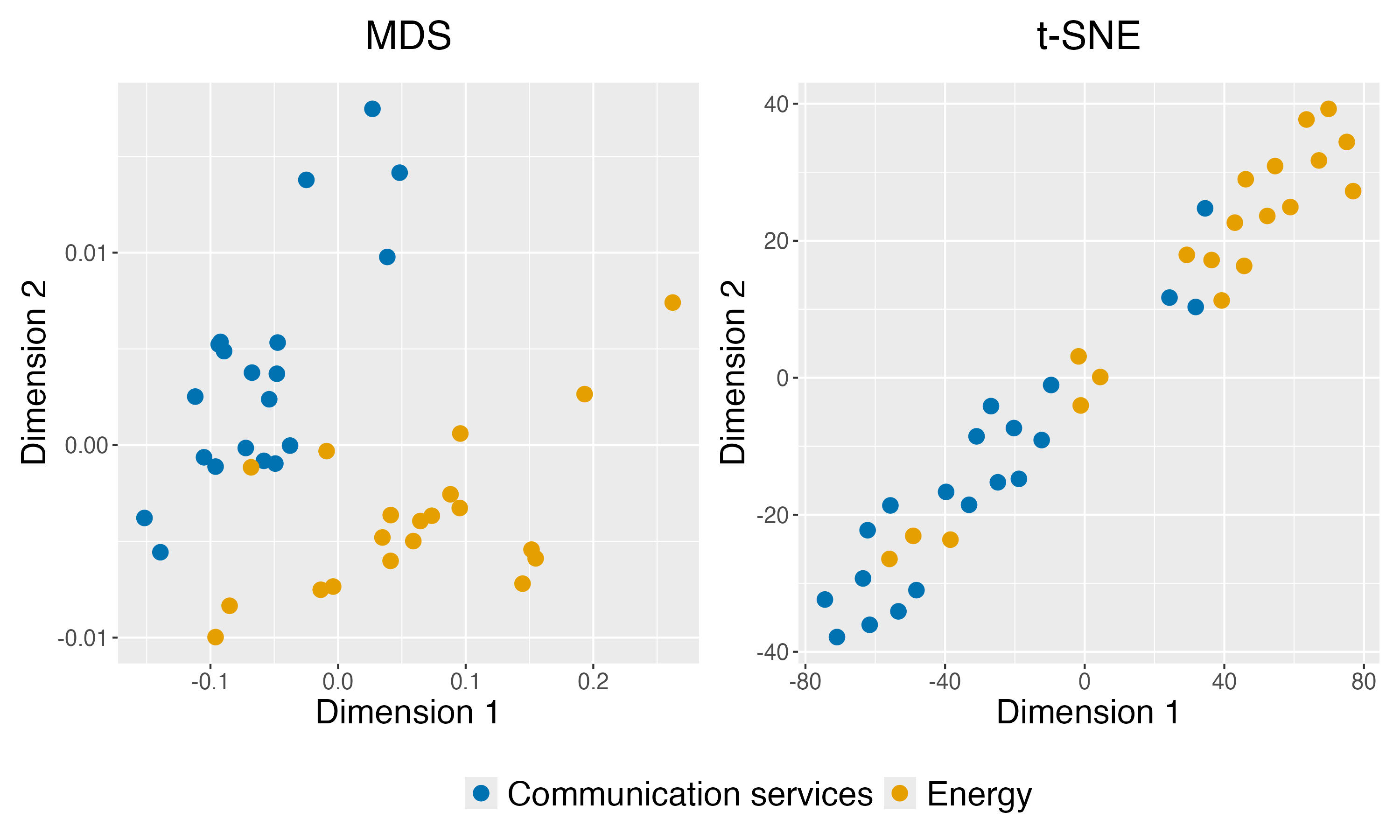}
\caption{Two-dimensional representations of the 40 FTS of intraday log-returns obtained through classical MDS (left panel) and t-SNE (right panel), based on the proposed MMD-based dissimilarity with $\mathcal{L}=\{1\}$ and bandwidth selected through the median heuristic. Colours indicate the economic sectors of the corresponding securities.}
\label{exploratory_analyses}
\end{figure}

As an exploratory analysis, we employ two complementary visualization techniques based on dimensionality reduction, namely classical multidimensional scaling (MDS) \citep{saeed2018survey} and $t$-distributed stochastic neighbour embedding (t-SNE) \citep{vandermaaten2008}, applied to the MMD-based dissimilarity matrix. While MDS seeks to preserve the overall dissimilarity structure of the collection of FTS, t-SNE places greater emphasis on preserving local neighbourhood relationships. Figure \ref{exploratory_analyses} displays the resulting two-dimensional representations, with different colours distinguishing securities from the CS and EN sectors. The MDS configuration provides a good representation of the original dissimilarity structure, as evidenced by a goodness-of-fit value of 0.965. Both visualizations allow us to examine, prior to the application of any clustering algorithm, the extent to which the distributional similarities between the FTS reflect the sector classification of the corresponding securities.

Both panels in Figure \ref{exploratory_analyses} reveal a substantial degree of separation between the two sectors. In the MDS representation, this separation is primarily driven by the first dimension, with most communication services securities taking negative values and most energy securities taking positive values. The latter also exhibit greater dispersion along this dimension, suggesting a higher degree of heterogeneity in their distributional characteristics. The t-SNE representation provides a complementary view of the underlying structure, revealing a gradual transition from a region predominantly occupied by communication services securities to another predominantly occupied by energy securities. Nevertheless, some overlap between the two sectors is apparent in both representations. These findings suggest that, although sector membership is closely associated with the distributional characteristics of the considered FTS, some securities exhibit similarities with those belonging to a different sector. 

It is worth comparing the MDS representation in Figure \ref{exploratory_analyses} with the corresponding representation obtained by \citet{lopez2025dependence} using the FQA-based dissimilarity for the same collection of securities (see Section 9 of the Supplementary Material in that paper). Although the latter also reveals a certain degree of separation between the two sectors, the overlap between the corresponding groups appears more pronounced. This observation is consistent with the results obtained in Scenario 3 of the simulation study, where the MMD-based approach substantially outperformed its FQA-based counterpart in discriminating between fGARCH(1,1) processes, a class of functional stochastic processes commonly used to model the volatility dynamics of financial FTS \citep{cerovecki2019functional}. These findings suggest that comparing the joint distributions of lagged functional observations through MMD may be particularly effective in revealing relevant distributional differences between financial time series.

Following the exploratory analysis, we apply the proposed clustering methodology to the collection of 40 FTS, setting the number of clusters to $K=2$, as in \citet{lopez2025dependence}. Table \ref{tab:financial_clustering} presents the resulting clustering partition alongside the classification of the securities into the CS and EN sectors, with the medoids marked with an asterisk. The obtained partition, comprising groups of 23 (Cluster 1) and 17 (Cluster 2) securities, broadly reflects the structure revealed by the t-SNE representation in Figure \ref{exploratory_analyses}, with Cluster 1 and Cluster 2 associated with the lower-left and upper-right regions of the plot, respectively. OMC and HAL are the medoids of Clusters 1 and 2, respectively. 

\begin{table}[!htb]
\centering
\small
\begin{tabular}{cp{0.42\textwidth}p{0.40\textwidth}}
\toprule
Cluster & Communication services & Energy \\
\midrule
1 & CHTR, CMCSA, CSCO, DIS, EA, FOX, FOXA, GOOG, GOOGL, IPG, META, NWS, NWSA, OMC$^{*}$, T, TMUS, VZ
  & COP, CVX, KMI, OKE, PSX, XOM \\
\midrule
2 & LYV, NFLX, TTWO
  & APA, BKR, DVN, EOG, EQT, FANG, HAL$^{*}$, HES, MPC, MRO, OXY, PXD, SLB, VLO \\
\bottomrule
\end{tabular}
\caption{Clustering partition obtained using the proposed methodology for the collection of 40 financial FTS. The medoids are marked with an asterisk.}
\label{tab:financial_clustering}
\end{table}

\begin{figure}[!htb]
\centering
\includegraphics[width=0.95\textwidth]{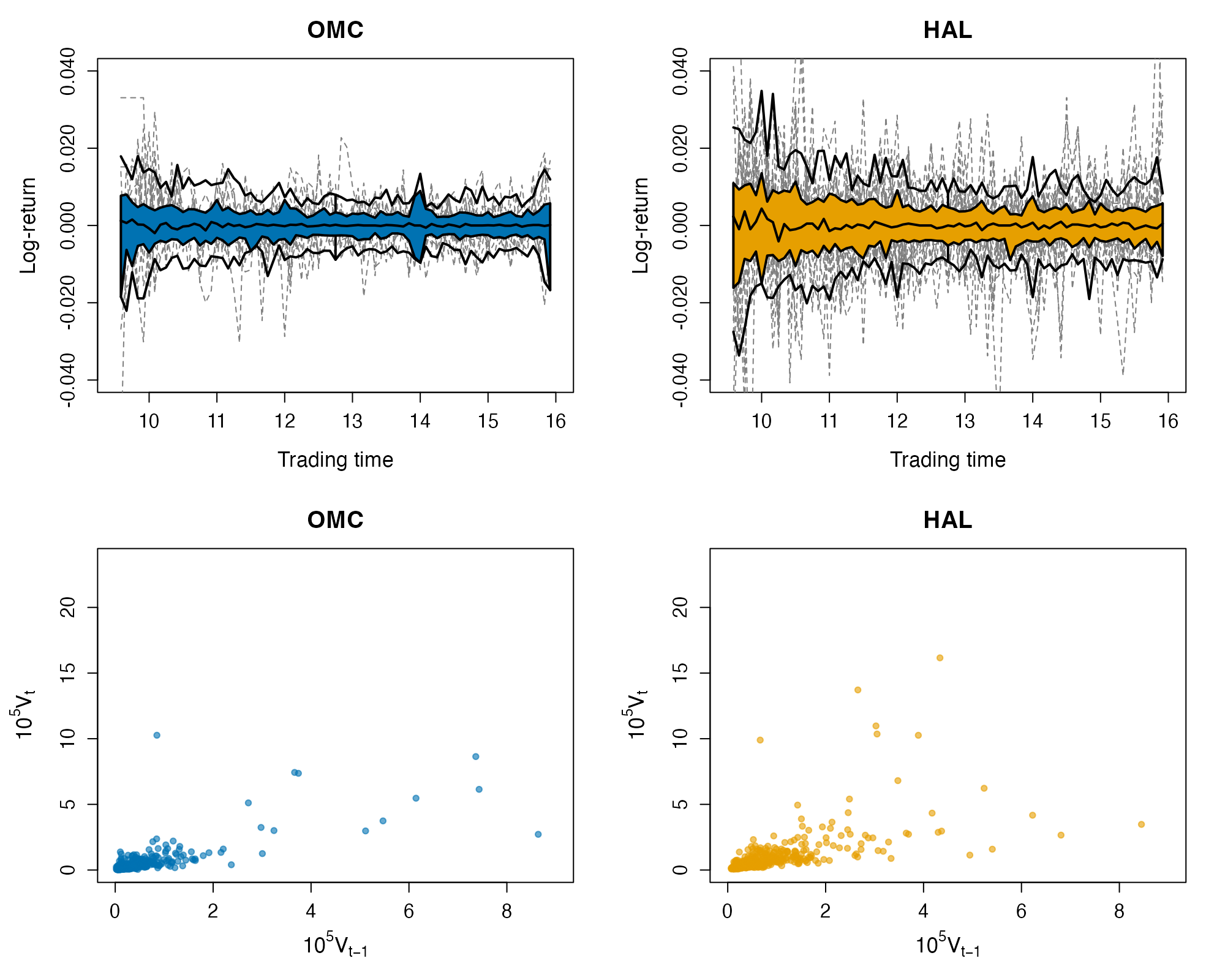}
\caption{Functional boxplots (upper panels) and scatterplots of consecutive squared $L^2$ norms of the functional observations (lower panels) for the FTS selected as medoids, OMC (left panels) and HAL (right panels). The squared norms are multiplied by $10^5$ for graphical readability.}
\label{visualizations}
\end{figure}

Since the proposed MMD-based dissimilarity accounts for distributional differences arising from both marginal behaviour and serial dependence, it is of interest to examine these two aspects of the probabilistic structure of the FTS selected as medoids. To illustrate differences between their marginal distributions, we employ functional boxplots \citep{sun2011functional}, whereas, to explore differences in their serial dependence structures, we consider scatterplots of consecutive squared $L^2$ norms of the functional observations, i.e., pairs $(V_{t-1},V_t)$, where $V_t=\|X_t\|_{\mathcal{H}}^2$. The latter representation is particularly informative in the context of financial FTS, as it allows us to investigate the temporal persistence of volatility. Figure \ref{visualizations} displays the resulting visualizations, with the upper panels corresponding to the functional boxplots and the lower panels to the scatterplots of lagged squared functional norms.

The functional boxplots in Figure \ref{visualizations} reveal noticeable differences between the marginal distributions of the two medoids. Although the median curves fluctuate around zero in both cases, HAL exhibits a substantially wider central region than OMC throughout most of the functional domain, reflecting greater intraday variability. The scatterplots in the lower panels provide further insights into the differences between the two securities, with HAL exhibiting a considerably more dispersed distribution of consecutive squared functional norms. Furthermore, the estimated lag-one Spearman autocorrelations of these quantities are 0.732 and 0.805 for OMC and HAL, respectively, suggesting differences in the persistence of volatility. A test for equality of these autocorrelations based on a paired moving block bootstrap yields a $p$-value below 0.05, providing further evidence of differences in the serial dependence structures of the two FTS. These findings collectively suggest that the distributional differences between the two medoids arise from both their marginal behaviour and their serial dependence structures, two aspects that are simultaneously taken into account by the proposed MMD-based dissimilarity.

The above application illustrates how MMD-based clustering can provide valuable insights into the probabilistic structures underlying a collection of FTS. More generally, clustering constitutes an important exploratory tool for identifying common patterns among time series and understanding the heterogeneity within a dataset. Beyond its exploratory value, clustering can also serve as a preliminary step in subsequent statistical tasks, such as forecasting \citep{bandara2020forecasting, lopez2025time}, where grouping series with similar probabilistic characteristics may facilitate the development of predictive models that exploit shared patterns. Both aspects are particularly relevant in the financial context, where understanding the behaviour of different securities and improving forecasting accuracy are objectives of considerable practical interest \citep{dias2015clustering, saenz2023data}.

\section{Discussion}\label{sectionconclusions}

In this paper, we have introduced a novel approach to clustering FTS based on MMD. A distinctive feature of the proposed methodology is that the comparison between functional stochastic processes is formulated in terms of the joint distributions of their lagged observations rather than through a predefined collection of statistical features. By relying on a characteristic kernel defined directly on a functional space, the proposed dissimilarity can, in principle, capture arbitrary differences between the considered distributions without requiring parametric assumptions about the underlying processes or preliminary dimension reduction.

The results of the simulation study highlight the particular suitability of the proposed methodology for clustering FTS exhibiting complex nonlinear serial dependence structures. In such settings, identifying statistical features capable of adequately distinguishing between the underlying processes can be a challenging task. The proposed distributional approach provides a natural way of circumventing this difficulty. Furthermore, its ability to account for differences in marginal distributions extends its applicability beyond clustering problems driven exclusively by temporal dependence. Nevertheless, the numerical results also indicate that specific feature-based approaches may be preferable when the relevant differences between processes are primarily associated with linear serial dependence. The application involving financial FTS illustrates the usefulness of the MMD-based approach. 

Several challenges associated with the proposed methodology deserve further attention. First, as evidenced by the bandwidth sensitivity analysis, the choice of the bandwidth parameter $\sigma$ may have a substantial impact on clustering accuracy. Although the median heuristic provides a convenient and generally reasonable default choice, the development of data-driven strategies specifically designed to optimize clustering performance constitutes an important direction for future research. In this regard, investigating criteria that jointly guide the selection of the bandwidth parameter and other hyperparameters, such as the set of relevant lags $\mathcal{L}$ or the number of clusters $K$, would be particularly interesting. A further challenge concerns the computational cost of the proposed methodology, particularly in large-scale applications involving numerous or long FTS. The development of computationally efficient approximations to the proposed dissimilarity, potentially based on approximations to the kernel or the empirical kernel mean embeddings, could considerably enhance the scalability of the approach. Finally, for the sake of simplicity and computational tractability, the proposed methodology adopts a pairwise approach based on the comparison of bivariate distributions of lagged functional observations. Although these distributions contain substantial information about the probabilistic structure of functional stochastic processes, they do not generally characterize their entire temporal dependence structure. A natural extension would therefore consist in applying the MMD framework to joint distributions involving more than two functional observations, thereby allowing for the identification of differences in higher-order temporal dependence structures.

\section*{Acknowledgments}

The author thanks Zayed University.

\section*{Code availability statement}

The code implementing the clustering approach proposed in this paper is available in the GitHub repository: \href{https://github.com/anloor7/Research/tree/main/mmd_fts}{https://github.com/anloor7/mmd\_fts}.

\section*{Data availability statement}

Data used in this paper are available at Refinitiv DataScope (\href{https://select.datascope.refinitiv.com/DataScope/}{https://select.datascope}).  

\section*{Disclosure statement}

The author declares that he has no conflicts of interest relevant to the content of this article.

\section*{Declaration of generative AI use}

AI agents were not used to obtain the statistical results or to write the manuscript. However, ChatGPT was used for minor language and stylistic refinements prior to submission.

\setstretch{0.9}
	\bibliographystyle{apalike}
	\bibliography{bibliography}
	
\end{document}